\pdfoutput=1
\documentclass[11pt,a4paper]{article}
\usepackage[margin=26mm,top=26mm,bottom=26mm,headheight=14pt,headsep=13pt,footskip=27pt]{geometry}
\usepackage[T1]{fontenc}
\usepackage[utf8]{inputenc}
\usepackage{lmodern}
\usepackage{amsmath,amssymb,amsthm,mathpazo,bm}
\usepackage{microtype}
\usepackage{graphicx}
\usepackage{booktabs,tabularx,array}
\usepackage[font=small,labelfont=bf,labelsep=period,skip=5pt]{caption}
\usepackage{subcaption}
\usepackage{float,placeins,xcolor,xurl,needspace}
\usepackage{fancyhdr,titlesec,enumitem}
\usepackage[numbers,sort&compress]{natbib}
\usepackage{hyperref}
\definecolor{link}{HTML}{205369}
\definecolor{running}{HTML}{485661}
\hypersetup{colorlinks=true,linkcolor=link,citecolor=link,urlcolor=link,
 pdftitle={Marginal Optimization Value of Evidence for Constrained Allocation},
 pdfauthor={Hengguan Huang, Yixuan Zhang, Yang Song, Jingqi Sun, Samir Bhatt},
 bookmarksnumbered=true,bookmarksopen=false}
\graphicspath{{figures/}}
\newcommand{\method}{\textsc{MOVE}}
\newcommand{\R}{\mathbb R}
\newcommand{\E}{\mathbb E}
\newcommand{\F}{\mathcal F}
\newcommand{\I}{\mathcal I}
\newcommand{\G}{\mathcal G}
\newcommand{\Cov}{\operatorname{Cov}}
\newcommand{\tr}{\operatorname{tr}}

\newcommand{\softplus}{\operatorname{softplus}}
\newcommand{\clip}{\operatorname{clip}}
\DeclareMathOperator*{\argmax}{arg\,max}
\newtheorem{theorem}{Theorem}
\newtheorem{proposition}{Proposition}
\newcolumntype{Y}{>{\raggedright\arraybackslash}X}
\floatstyle{plaintop}
\newfloat{algorithm}{tbp}{loa}
\floatname{algorithm}{Algorithm}
\setlist[itemize]{leftmargin=1.5em,itemsep=3pt,topsep=5pt,parsep=0pt}
\titleformat{\section}{\normalfont\Large\bfseries}{\thesection}{.65em}{}
\titleformat{\subsection}{\normalfont\large\bfseries}{\thesubsection}{.65em}{}
\titlespacing*{\section}{0pt}{15pt plus 3pt minus 2pt}{6pt}
\titlespacing*{\subsection}{0pt}{11pt plus 2pt minus 2pt}{4pt}
\titlespacing*{\paragraph}{0pt}{6pt plus 1pt minus 1pt}{.55em}
\renewcommand{\arraystretch}{1.1}

\title{Marginal Optimization Value of Evidence\\for Constrained Allocation}
\author{Hengguan Huang$^{1,*}$,\quad Yixuan Zhang$^{1}$,\quad Yang Song$^{2}$,\quad
 Jingqi Sun$^{1}$,\quad Samir Bhatt$^{3,*}$}
\date{}
\makeatletter
\renewcommand{\maketitle}{%
  \thispagestyle{plain}
  \begingroup\centering
  {\fontsize{20}{24}\selectfont\bfseries\@title\par}
  \vspace{12pt}
  {\fontsize{11}{14}\selectfont\@author\par}
  \vspace{6pt}
  {\small
   $^1$\,Copenhagen University (ku.dk), Denmark\par
   $^2$\,University of Copenhagen (alumni.ku.dk), Denmark\par
   $^3$\,Imperial College London (ic.ac.uk), United Kingdom\par}
  \vspace{5pt}
  {\footnotesize $^*$\,Corresponding authors\quad
   \href{mailto:hengguan.huang@sund.ku.dk}{hengguan.huang@sund.ku.dk}\enspace (H.H.)\qquad
   \href{mailto:s.bhatt@imperial.ac.uk}{s.bhatt@imperial.ac.uk}\enspace (S.B.)\par}
  \endgroup
  \vspace{12pt}\hrule height .45pt\relax}
\makeatother
\renewenvironment{abstract}
  {\par\vspace{7pt}\begingroup\small\noindent\textbf{Abstract.}\enspace\ignorespaces}
  {\par\endgroup\vspace{9pt}\hrule height .35pt\relax}
\begin{document}
\maketitle
\begin{abstract}
Allocating limited resources under incomplete information requires choosing which evidence to acquire before choosing an allocation. Yet reducing uncertainty need not resolve which feasible allocation is preferable. We introduce Marginal Optimization Value of Evidence (MOVE), an acquisition rule that targets uncertainty in utility differences between feasible allocations. MOVE pairs predicted covariance reduction with the sensitivity of an entropy-smoothed allocation value, so that constraints shape which observations are useful. We establish an exact allocation-contrast interpretation and connect the implemented score to reoptimization value through explicit virtual-update and prediction-error terms, without assuming that the learned model is a coherent posterior. A masked-evidence model supplies query estimates, and an exact discrete solver returns the final allocation. In an end-to-end comparison across 96 held-out allocation instances spanning 32 county subsets and three objectives, MOVE achieves higher overall utility than all evaluated baselines with the same query budget.
\end{abstract}
\section{Introduction}
An allocation system with limited resources often has two decisions to make: which evidence to obtain and which candidates to select. Consider an outreach program that must choose a fixed-size group of counties while meeting budget and coverage requirements. Evidence that resolves which of two feasible groups has higher utility can improve the allocation; an update that merely raises every group's utility equally cannot. Thus, a query can be informative about utilities without being informative about the choice. The relevant comparison is between complete feasible allocations.

Valuing observations by their downstream consequences is a classical idea in knowledge-gradient methods and goal-oriented experimental design \citep{frazier2009kg,kandasamy2019mps,neiswanger2022decision}. Active feature acquisition provides conditional models and policies for purchasing missing measurements \citep{ma2019eddi,covert2023dynamic,valancius2024aco}, while sufficient-information analyses identify objective directions that determine an optimization decision \citep{bennouna2025data,ye2026decision}. Our focus is a concrete design question at their intersection: \emph{how should a query be valued when it reveals a block of correlated evidence about a candidate, but its benefit depends on competition among constrained allocations?} A candidate's marginal uncertainty alone does not describe how that observation changes the comparison.

We approach this question through \emph{feasible-allocation contrasts}: utility differences between allocations that satisfy all constraints. This perspective imposes two requirements on acquisition. A rule should reflect which feasible alternatives are competitive at the current information state, and how a candidate observation could reduce uncertainty about their relative utilities. Constraints determine the alternatives; the joint utility model determines what a query can reveal about them. The value of the same evidence block can therefore change when a different coverage requirement changes the feasible alternatives. Our hypothesis is that targeting these contrasts is more useful than reducing utility uncertainty without regard to the feasible choices.

We propose \method{}, short for Marginal Optimization Value of Evidence, to implement this perspective. At each step, the method pairs the predicted utility-covariance reduction from a query with the sensitivity of an entropy-smoothed allocation value. The resulting score averages uncertainty reductions along feasible-allocation contrasts, weighting each reduction by its relevance to the current decision. Beyond the ideal-posterior case, we relate the implemented score to reoptimization value through errors restricted to feasible-allocation contrasts. This separates the role of decision geometry from the accuracy of the learned updates. A learned masked-evidence model estimates the moments needed for acquisition; smoothing is used only to choose evidence, and the final allocation is solved exactly for the predicted utilities.

We evaluate \method{} across a suite of county-subset allocation problems assembled from public health and demographic data. The held-out evaluation combines 32 county subsets with three objectives, producing 96 allocation instances across 324 counties and 17 states, with eight subsets per Census region. Counties are disjoint across training, development, and test partitions. At the same query budget, \method{} achieves higher overall utility than all evaluated external acquisition baselines. Within the same predictor architecture, we also compare \method{} with variants that change the acquisition rule or the evidence representation. Objective-wise results, constraint slices, and source-use analyses examine where gains occur and how queries change with the objective.

Our contributions are threefold:
\begin{itemize}
\item \textbf{An allocation-contrast perspective.} We formulate policy-conditioned evidence acquisition around uncertainty in the utility differences between feasible allocations, making the acquisition target depend on the choices available to the allocator.
\item \textbf{A sensitivity-based acquisition rule.} We introduce \method{}, which combines predicted covariance reduction with allocation sensitivity to score evidence queries. A value bound relates the learned covariance updates to reoptimization gains and one-step decision value.
\item \textbf{Empirical validation and analysis.} Across the public-data allocation suite, \method{} attains the highest overall utility among the evaluated same-budget methods. We compare variants of the method and examine which evidence it acquires under each objective.
\end{itemize}

\section{Problem formulation}
\label{sec:problem}

\paragraph{A county allocation example.}
Consider an outreach program that must select four of 15 counties within a resource budget. Under the equity objective, at least two selected counties must have high social vulnerability. We call a feasible selection a \emph{slate}. Suppose two slates share three counties. One assigns the fourth place to county~A and the other to county~B. The difference in their total utilities is $u_A^\star-u_B^\star$.

A county has four \emph{evidence blocks}, each containing related measurements. The policy description specifies the equity objective, and the source description identifies the measurements in a block. For example, the surveillance block contains recent case rates and trends. A binary \emph{mask} records which blocks are visible. Initially, one block per county is visible, along with selection costs and quota membership. If A's surveillance block is hidden, one \emph{query} reveals all its recorded measurements and marks the block as observed. The updated predictions may reverse the preference between A and B. The next query can depend on what was revealed. After four queries, the solver selects the feasible slate with the highest predicted total utility. The query budget and the number of places on the slate are specified separately (Appendix~\ref{app:evidence} and Eq.~\eqref{eq:feasible}).

\paragraph{Utilities and observations.}
For $n$ candidates, let $p$ describe the utility objective and let the nonempty family $\F\subseteq\{0,1\}^n$ encode the resource and coverage constraints. An allocation $s\in\F$ selects candidate $i$ when $s_i=1$. Write $Z$ for the known information, including $p$, $\F$, source descriptions and public metadata. The unknown utility vector $u^\star\in\R^n$ and the collection of evidence blocks $X=(X_{ib})$ have joint law $\mathbb{P}(u^\star,X\mid Z)$. This law defines the decision problem. The learned model in Section~\ref{sec:posterior} estimates conditional moments from partial observations without requiring a fully specified posterior.

\paragraph{Adaptive queries and terminal decision.}
Let $O_k$ index the observed blocks after $k$ queries. The state $\I_k=(Z,O_k,X_{O_k})$ records the public information, the mask and the observed values. A query policy $\rho_k(\cdot\mid\I_k)$ may randomize over the legal set $\G(\I_k)=\{(i,b)\colon (i,b)\notin O_k\}$. Querying $g_k=(i,b)$ costs $c_{g_k}>0$, returns $Y_{g_k}=X_{ib}$ and sets $O_{k+1}=O_k\cup\{g_k\}$. Thus each block can be revealed once. Future outcomes used to construct utility labels are never queryable.

For $K$ unit-cost queries and a terminal rule $d_K$ with $\hat s=d_K(\I_K)\in\F$, the objective is
\[
  \max_{\rho,d_K}\ \E_{\mathbb{P},\rho}\!\left[(u^\star)^\top d_K(\I_K)\mid\I_0\right].
\]
The expectation averages over the unknown utilities and hidden evidence conditional on the initial observations, and over any randomization in the query policy. In a fixed retrospective instance, each response is a stored measurement. The acquisition budget limits the number of reveals, while $\F$ remains fixed. For evaluation, $s^\star\in\argmax_{s\in\F}(u^\star)^\top s$ is the oracle allocation.

\section{MOVE: acquiring evidence about competing allocations}
\label{sec:method}
\begin{figure}[!htb]
\centering
\includegraphics[width=\linewidth]{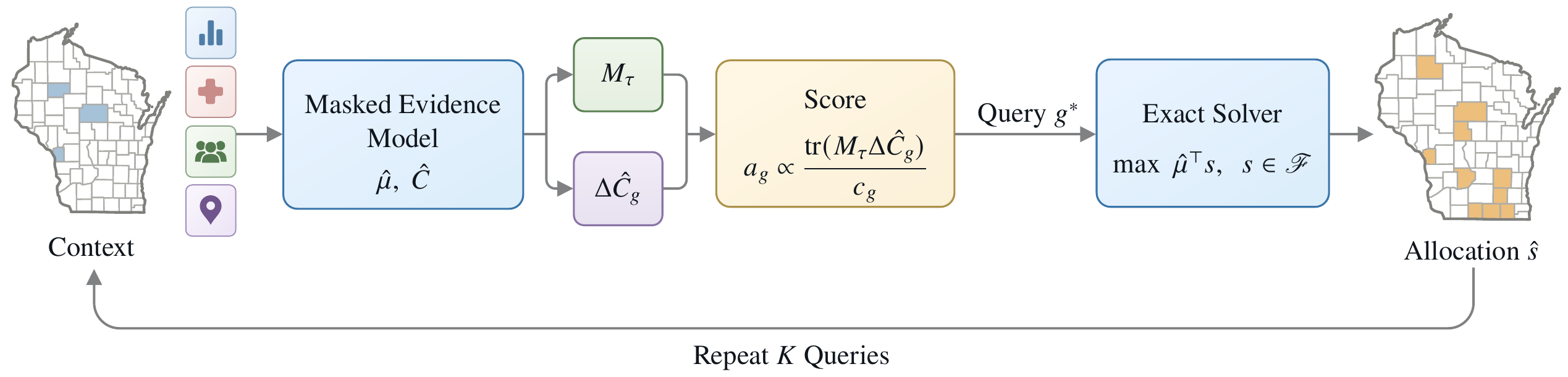}
\caption{The MOVE acquisition loop. The masked model supplies utility estimates and predicts hidden evidence; virtual reveals reuse that model without accessing real hidden blocks. The feasible family determines allocation sensitivity and constrains the final solver. Only the selected query reveals real evidence. Smoothing guides acquisition, whereas the final allocation uses the updated predicted mean and an exact discrete solver.}
\label{fig:overview}
\end{figure}

\paragraph{Overview.}
A useful query resolves uncertainty that can change a comparison between feasible allocations. Figure~\ref{fig:overview} shows MOVE's four modules: \emph{utility inference} estimates joint utility moments; \emph{allocation sensitivity} identifies relevant utility directions; \emph{virtual reveals} estimate query-specific covariance reductions; and \emph{query selection} pairs the latter two quantities to choose an observation. Each real reveal updates the evidence state. Once the query budget is spent, an exact solver selects an allocation from the updated predicted utilities.

\subsection{Inferring utilities from masked evidence}
\label{sec:posterior}
Independent candidate uncertainties can miss how a query changes beliefs about other candidates. We therefore predict \emph{joint} utility moments. A frozen encoder embeds policy/source text; trainable projections fuse it with observed-block encodings, explicit mask bits, missing-block embeddings, and public metadata. Mask bits distinguish missing entries from observed values, including genuine zero-valued measurements. With trainable parameters $\theta$, the model outputs
\begin{equation}
 \hat\mu_\theta(\I)\in\R^n,\qquad
 C_\theta(\I)=D_\theta(\I)+L_\theta(\I)L_\theta(\I)^\top\in\R^{n\times n}.
 \label{eq:posterior}
\end{equation}
Here $\hat\mu_\theta$ is the predicted utility mean, $C_\theta$ the joint utility-covariance estimate, $D_\theta$ a positive diagonal matrix, and $L_\theta\in\R^{n\times r}$ a factor of rank at most $r=4$. The off-diagonal entries of $C_\theta$ represent cross-candidate dependence. For candidate $i$, $D_{\theta,ii}=\softplus(\eta_i)+10^{-6}$, where $\eta_i$ is a scalar model output and $\softplus(z)=\log(1+e^z)$. The model also predicts hidden evidence. Training masks separate observed inputs from hidden evidence and utility targets; evaluation labels never become inputs. These outputs provide a shared utility representation for allocation sensitivity and hypothetical evidence updates. Appendix~\ref{app:implementation} gives implementation details.

\subsection{Identifying allocation-sensitive utility directions}
\label{sec:sensitivity}
The exact optimizer is locally constant away from decision boundaries. We obtain sensitivity by smoothing the value over \emph{feasible allocations}, so budget and coverage constraints enter the score directly. For utility vector $u\in\R^n$ and temperature $\tau>0$, define
\begin{equation}
 V_\tau(u)=\tau\log\sum_{s\in\F}e^{u^\top s/\tau},\qquad
 \pi_\tau(s;u)=\frac{e^{u^\top s/\tau}}{\sum_{s'\in\F}e^{u^\top s'/\tau}}.
 \label{eq:gibbs}
\end{equation}
The value $V_\tau$ smooths the hard maximum $V_0(u)=\max_{s\in\F}u^\top s$; $\pi_\tau$ assigns Gibbs weights to feasible allocations. Writing $\tilde s_\tau(u)=\E_{s\sim\pi_\tau}[s]$ for their mean, the Hessian with respect to $u$ is
\begin{equation}
 M_\tau(u)=\nabla_u^2 V_\tau(u)
 =\frac{\E_{s\sim\pi_\tau}[ss^\top]-\tilde s_\tau(u)\tilde s_\tau(u)^\top}{\tau}\succeq0.
 \label{eq:sensitivity}
\end{equation}
For direction $v\in\R^n$, $v^\top M_\tau v=\operatorname{Var}_{s\sim\pi_\tau}(v^\top s)/\tau$: weight increases when feasible allocations disagree along $v$. When several feasible allocations have similar predicted utility, the Hessian combines their disagreements across utility directions. We evaluate $\widehat M=M_\tau(\hat\mu_\theta(\I))$ once per state, fixing $\tau$ for differentiation and query comparison (Appendix~\ref{app:implementation}). The Gibbs weights define the acquisition sensitivity. The final decision is obtained by discrete optimization of the updated predicted utilities.

\subsection{Estimating what each query would reveal}
\label{sec:virtual}
Uncertainty is useful to acquisition only when a query can reduce it. We insert hypothetical evidence into the queried slot and rerun the \emph{same} masked model. Each candidate reveal is evaluated in a separate copy of the current observed state. Write $C_\theta(\I,Y_g)$ for the resulting covariance and $\widehat\E_g$ for numerical integration over predicted responses $Y_g$. In the experiments we evaluate the updated covariance once per query, at the predicted mean of the missing block (Appendix~\ref{app:model}). The estimated reduction is
\begin{equation}
 \widehat{\Delta C}_g=\Pi_{\succeq0}\!\left(\operatorname{sym}\!\left[
 C_\theta(\I)-\widehat\E_g C_\theta(\I,Y_g)\right]\right).
 \label{eq:virtual}
\end{equation}
For a square matrix $A$, $\operatorname{sym}(A)=(A+A^\top)/2$; $\Pi_{\succeq0}$ replaces negative eigenvalues by zero. This produces a positive-semidefinite update whose pairing with allocation sensitivity yields a nonnegative query score. Virtual states are discarded after scoring, so only the selected query accesses real hidden evidence. Appendix~\ref{app:implementation} describes virtual covariance evaluation.

\subsection{Selecting evidence and returning an allocation}
\label{sec:selection}
To prioritize uncertainty reduction that affects the decision, we pair the query-specific matrix with the shared allocation sensitivity:
\begin{equation}
 \widehat a_g=\frac{1}{2c_g}\tr\!\left(\widehat M\widehat{\Delta C}_g\right).
 \label{eq:move}
\end{equation}
Here $\widehat a_g$ is a score per unit cost and $\tr$ sums diagonal entries. Let $\G(\I_k)$ contain the still-hidden candidate--block pairs. We query $g_k\in\argmax_{g\in\G(\I_k)}\widehat a_g$ and update $\I_{k+1}$ with its response and mask. After $K$ unit-cost queries, the loop returns
\begin{equation}
 \hat s\in\argmax_{s\in\F}\hat\mu_\theta(\I_K)^\top s.
 \label{eq:final}
\end{equation}
The solver is exact for the \emph{predicted} objective. Algorithm~\ref{alg:move} in Appendix~\ref{app:implementation} gives the complete loop. Cost normalization defines a heuristic for unequal-cost affordable queries; the experiments and exact-ranking result use equal costs.

\paragraph{Computation.}
With $m=|\F|$ cached feasible indicators, dense sensitivity costs $O(mn^2)$. Each candidate query additionally requires one virtual model evaluation and an $O(n^3)$ eigendecomposition. The evaluated instances have $n=15$ and at most $\binom{15}{4}=1365$ slates before filtering. We cache the feasible indicators once per instance and reuse them for scoring and terminal optimization. For a fixed slate size $h$, at most $\binom{n}{h}$ subsets must be checked. This count grows polynomially in $n$ for fixed $h$ and can grow exponentially when $h$ increases with $n$.

\subsection{Why the score targets allocation-relevant evidence}
\label{sec:theory}
We first characterize the geometry of the implemented score, then analyze its ideal-posterior counterpart. Fix a mean vector $\mu\in\R^n$ and any symmetric covariance-change matrix $\Delta C_g$, and write $a_g=\tr(M_\tau(\mu)\Delta C_g)/(2c_g)$.

\begin{proposition}[Allocation contrasts]
\label{prop:contrast}
For independent $s,s'\sim\pi_\tau(\cdot;\mu)$,
\begin{equation}
 a_g=\frac{1}{4\tau c_g}\E_{s,s'}\!\left[(s-s')^\top\Delta C_g(s-s')\right].
 \label{eq:contrast}
\end{equation}
For the contrast space $\mathcal D_\F=\operatorname{span}\{s-s':s,s'\in\F\}$,
$\ker M_\tau(\mu)=\mathcal D_\F^\perp$.
\end{proposition}
Here $\ker$ is the null space and $\mathcal D_\F^\perp$ contains directions constant across feasible allocations. Substituting $\mu=\hat\mu_\theta(\I)$ and $\Delta C_g=\widehat{\Delta C}_g$ gives the same identity for the implemented score: its contrast-based form holds after virtual approximation and PSD projection. Thus the weighting excludes decision-invariant utility directions. For fixed-size slates, a covariance reduction purely along $\mathbf1$ gets zero weight; a common-factor observation can still matter if it informs relative utilities.

\paragraph{Why more variance reduction can have zero decision value.}
\label{sec:variance-separation}
Consider a one-query instance that selects one of two candidates, with $\F=\{(1,0)^\top,(0,1)^\top\}$ and utilities $u^\star=(u_0+A+B,u_0+A-B)^\top$. The offset $u_0>a+b$ is known; $A$ and $B$ are independent, uniform on $\{-a,a\}$ and $\{-b,b\}$, with $0<b<a$. Two unit-cost queries reveal either $A$ or $B$ exactly. Total-variance acquisition and ideal MOVE use the same exact prior and covariance reductions. A query's decision value is the expected increase in the best posterior-mean allocation value.

\begin{table}[H]
\centering
\caption{Exact query values in the two-candidate construction at the initial tie; $\tau>0$ is the smoothing temperature.}
\label{tab:variance-separation}
\small
\begin{tabular}{lccc}
\toprule
Query & \shortstack{Total variance\\reduction} & \shortstack{Decision\\value} & \shortstack{Ideal MOVE\\score} \\
\midrule
Reveal $A$ (common shift) & $2a^2$ & $0$ & $0$ \\
Reveal $B$ (contrast) & $2b^2$ & $b$ & $b^2/(2\tau)$ \\
\bottomrule
\end{tabular}
\end{table}

Revealing $A$ removes more total variance but shifts both posterior means equally, leaving the choice unresolved. Revealing $B$ identifies the better candidate and increases expected allocation utility by $b$. For every $0<b<a$ and $\tau>0$ in this construction, total-variance acquisition selects a zero-value query, whereas ideal MOVE selects the informative contrast (Table~\ref{tab:variance-separation}). \emph{Even with exact beliefs, total-variance reduction need not improve the decision}: allocation sensitivity distinguishes shared uncertainty from uncertainty about the choice. Appendix~\ref{app:geometry} gives the calculation; Section~\ref{sec:components} evaluates learned estimates.

\paragraph{Local information value.}
For the VOI analysis, assume that all conditional means and covariances come from the same posterior over $u^\star$, with finite second moments. Define $\mu=\E[u^\star\mid\I]$, $\mu_g^+=\E[u^\star\mid\I,Y_g]$, $C=\Cov(u^\star\mid\I)$, and $C_g^+=\Cov(u^\star\mid\I,Y_g)$. Total covariance gives $\Delta C_g=C-\E[C_g^+\mid\I]=\Cov(\mu_g^+\mid\I)\succeq0$. For either the hard value $V_0$ or the smooth value $V_\tau$, the one-step value of information is
\begin{equation}
 \mathrm{VOI}_t(g\mid\I)=\E[V_t(\mu_g^+)\mid\I]-V_t(\mu),\qquad t\in\{0,\tau\}.
 \label{eq:voi}
\end{equation}
The index $t$ selects hard or smoothed value. This is expected gross gain, before deducting cost; the hard version also equals expected Bayes-regret reduction (Appendix~\ref{app:voiproof}).
\begin{proposition}[Local information value]
\label{prop:localvoi}
Under this posterior model, fix $\I$, $\F$, and $\tau>0$. If the Hessian of $V_\tau$ is $L_3$-Lipschitz in operator norm along the segments from $\mu$ to $\mu_g^+$, and $\E[\|\mu_g^+-\mu\|_2^3\mid\I]<\infty$, then
\begin{equation}
 \left|\mathrm{VOI}_\tau(g\mid\I)-\tfrac12\tr(M_\tau(\mu)\Delta C_g)\right|
 \leq\frac{L_3}{6}\E[\|\mu_g^+-\mu\|_2^3\mid\I].
 \label{eq:voi-bound}
\end{equation}
\end{proposition}
Here $L_3$ bounds Hessian variation and $\|\cdot\|_2$ is the Euclidean norm. The posterior-mean martingale cancels the linear term in a Taylor expansion, leaving the trace as a local approximation to one-step expected value.

The same posterior model yields $\mathrm{VOI}_\tau(g)=\tau\E[\mathrm{KL}(\pi_\mu\|\pi_{\mu_g^+})\mid\I]$ and $|\mathrm{VOI}_\tau(g)-\mathrm{VOI}_0(g)|\leq\tau\log|\F|$. Appendix~\ref{app:divergence} gives the derivations. Section~\ref{sec:learned-bridge} extends this analysis to learned updates by making their prediction and integration errors explicit.

\paragraph{Exact ranking in a restricted case.}
The local rule has an exact ranking interpretation when only two allocations are feasible.
\begin{proposition}[Two-allocation Gaussian ranking]
\label{prop:twoslate}
Under the posterior model above, let $\F=\{s_a,s_b\}$ with $s_a\ne s_b$ and common query cost $c>0$. Set $d=s_a-s_b$, $\delta=d^\top\mu$, and $q_g=d^\top\Delta C_gd$. If $d^\top(\mu_g^+-\mu)\mid\I\sim\mathcal N(0,q_g)$ for every legal query, ideal MOVE and hard one-step VOI induce identical query rankings, including ties.
\end{proposition}
Here $d$ is the allocation contrast and $q_g$ is its posterior-mean update variance. Both criteria increase with $q_g$; Appendix~\ref{app:twoslate} provides the closed form and proof.

\subsection{From learned updates to decision value}
\label{sec:learned-bridge}
The practical rule uses learned means and a projected covariance update. To analyze these quantities directly, fix $\I,\F,\tau$ and let $Q_g$ be the normalized, nonnegative virtual-response measure used by numerical integration, including a single-point rule. Write $\hat\mu=\hat\mu_\theta(\I)$, $z_g(y)=\hat\mu_\theta(\I,y)-\hat\mu$, and $S_g=\E_{Q_g}[z_gz_g^\top]$. Let $P$ project onto $\mathcal D_\F$. The smooth value of reoptimizing after a virtual reveal, relative to retaining the current Gibbs allocation, is
\begin{equation}
 J_g=\frac{\E_{Q_g}[V_\tau(\hat\mu+z_g)-V_\tau(\hat\mu)-\tilde s_\tau(\hat\mu)^\top z_g]}{c_g}
 =\frac{\tau}{c_g}\E_{Q_g}\mathrm{KL}(\pi_{\hat\mu}\|\pi_{\hat\mu+z_g}).
 \label{eq:learned-recourse}
\end{equation}
Subtracting the value change of the current allocation isolates the benefit of reoptimization and permits nonzero mean drift in learned updates. MOVE continues to select queries using Eq.~\eqref{eq:move}.

\begin{theorem}[Learned-score value bridge]
\label{thm:learned-bridge}
For finite nonempty $\F$, $c_g>0$, and finite third projected update moments, let $L_3$ be a Hessian Lipschitz constant of $V_\tau$ along projected update segments. With $\widehat M=M_\tau(\hat\mu)$ and the actual $\widehat{\Delta C}_g$ from Eq.~\eqref{eq:virtual},
\begin{equation}
 |J_g-\widehat a_g|\leq\epsilon_g:=
 \frac{\|\widehat M\|_F\,\|P(\widehat{\Delta C}_g-S_g)P\|_F}{2c_g}
 +\frac{L_3}{6c_g}\E_{Q_g}\|Pz_g\|_2^3.
 \label{eq:learned-score-bound}
\end{equation}
For true posterior means $\mu,\mu_g^+$, set $e_0=\|P(\hat\mu-\mu)\|_2$ and $e_g=\E[\|P(\hat\mu_\theta(\I,Y_g)-\mu_g^+)\|_2\mid\I]$. Let $\xi_g$ be the absolute virtual-integration error in the unnormalized gain in Eq.~\eqref{eq:learned-recourse}, relative to the actual response law. Then, for $D_\F=\max_{s,s'\in\F}\|s-s'\|_2$,
\begin{equation}
 \left|\frac{\mathrm{VOI}_0(g\mid\I)}{c_g}-\widehat a_g\right|
 \leq B_g:=\epsilon_g+
 \frac{\tau\log|\F|+D_\F(e_0+e_g)+\xi_g}{c_g}.
 \label{eq:learned-true-voi}
\end{equation}
\end{theorem}
The first bound measures agreement between the implemented covariance reduction and virtual mean changes \emph{in allocation-relevant directions}. The second adds prediction, integration, and smoothing errors. If $g^\star$ maximizes true one-step VOI per cost and $\widehat g$ maximizes MOVE, the selection loss is at most $B_{g^\star}+B_{\widehat g}$ under the stated error bounds. Appendix~\ref{app:learned-bridge} proves these results for arbitrary learned updates with finite moments.

\paragraph{From query value to the learned allocation.}
Let $\hat s_0$ and $\hat s_g^+(Y_g)$ be the discrete allocations obtained from the learned means before and after one reveal, using the solver in Eq.~\eqref{eq:final}. Their expected utility gain under the actual response law is $A_g=\E[(\mu_g^+)^\top\hat s_g^+\mid\I]-\mu^\top\hat s_0$. Under the conditions of Theorem~\ref{thm:learned-bridge},
\begin{equation}
 \left|\frac{A_g}{c_g}-\widehat a_g\right|
 \leq B_g+\frac{D_\F(e_0+e_g)}{c_g}.
 \label{eq:learned-terminal-main}
\end{equation}
The additional term accounts for prediction error in the terminal decisions along feasible-allocation contrasts. This extends the score--value connection to the discrete allocation returned by the learned model. Appendix~\ref{app:learned-bridge} derives the result.

\section{Experiments}
\label{sec:experiments}
We test allocation-sensitive acquisition across county subsets, policy objectives, and constraint conditions. We first compare final allocation quality, then examine score components and objective-conditioned query behavior.

\subsection{Evaluation setting}
\label{sec:evalsetting}
\label{sec:benchmark}
\noindent\textbf{Allocation problems and public data.}
We aggregate CDC surveillance and vaccination records, CDC/ATSDR and CDC PLACES attributes, and NCHS and Census population, rurality, and adjacency records. A \emph{county subset} (the base context) specifies 15 candidate counties and a reference week. Combining it with each of three objectives---incidence, severe outcomes, and equity---defines three allocation instances with public costs and coverage requirements. Each instance selects four counties and queries surveillance, severe-risk, equity/access, or spillover blocks. Appendix~\ref{app:benchmark} gives source releases, eligibility and aggregation rules, and objective definitions.

\noindent\textbf{Coverage and protocol.}
The collection contains 96 county subsets and 288 objective-conditioned instances, covering 960 unique counties across 50 states or equivalents. County-disjoint training/development/test partitions contain 48/16/32 subsets. The 32 test subsets cover 324 counties in 17 states, span all four Census regions equally, and yield 96 held-out instances. Counties can recur across subsets within one partition. Resampling keeps each subset and its three objective variants together. These construction and split requirements determine the evaluated county pool. Initially one block per county is observed. All acquisition methods share $K=4$ additional unit-cost queries, initial masks, public information, and the exact final solver. Future two-week outcomes enter utility supervision and evaluation, never queryable inputs. Appendix~\ref{app:benchmark} reports the split composition and geographic overlap.

\noindent\textbf{Baselines and comparison design.}
We compare Uncertainty, EDDI, Dynamic MI, ACO, ReAct, and Toolformer \citep{ma2019eddi,covert2023dynamic,valancius2024aco,yao2023react,schick2023toolformer} through the same candidate--block query interface. The language-model baselines, ReAct and Toolformer, share the \path{gemma-3-4b-it} backbone. Ridge and decision-focused learning (DFL) plug-ins use the initial evidence without querying \citep{hoerl1970ridge,donti2017task,wilder2019melding}. Uncertainty ranks hidden blocks by their average feature variance in the training set and predicts utilities with ridge regression. Table~\ref{tab:main} compares complete systems with their respective predictors. A difference in utility can therefore reflect both prediction and query selection. Table~\ref{tab:ablation} compares variants that share the MOVE predictor architecture. Appendix~\ref{app:baselines} specifies the predictor and routing implementations.

\noindent\textbf{Metrics and uncertainty.}
Our primary metric is the mean across episodes of the utility ratio $[(u^\star)^\top\hat s]/[(u^\star)^\top s^\star]$. Oracle-set Jaccard measures agreement with the oracle selection. Policy response measures the mean pairwise slate dissimilarity across a context's objectives. Paired 95\% intervals use 500 resamples of the 32 test subsets, keeping all three objectives together. They quantify subset-resampling uncertainty; component results are point estimates. Appendix~\ref{app:statistics} defines the metrics and statistical units.

\begin{table}[ht]
\centering
\caption{Main results across the public-data allocation suite. Utility ratio is primary, Jaccard secondary, and policy response diagnostic. The reference plug-ins use no additional evidence; acquisition methods share budget $K$ (Section~\ref{sec:evalsetting}).}
\label{tab:main}
\small
\begin{tabular}{@{}lrrrr@{}}
\toprule
Method & Utility ratio $\uparrow$ & Jaccard $\uparrow$ & Policy response & Budget \\
\midrule
Ridge plug-in & 0.791 & 0.352 & 0.772 & 0 \\
DFL plug-in & 0.772 & 0.346 & 0.772 & 0 \\
\midrule
Uncertainty & 0.814 & 0.384 & 0.760 & $K$ \\
EDDI & 0.797 & 0.374 & 0.741 & $K$ \\
Dynamic MI & 0.809 & 0.379 & 0.737 & $K$ \\
ACO & 0.797 & 0.344 & 0.814 & $K$ \\
ReAct & 0.811 & 0.363 & 0.834 & $K$ \\
Toolformer & 0.795 & 0.361 & 0.813 & $K$ \\
\midrule
\textbf{\method{}} & \textbf{0.878} & \textbf{0.486} & 0.801 & $K$ \\
\bottomrule
\end{tabular}
\end{table}

\subsection{Allocation quality}
\label{sec:overall}
MOVE achieves the highest utility among the evaluated systems: 0.878 versus 0.814 for Uncertainty (Table~\ref{tab:main}). The paired difference is 0.064 with 95\% interval [0.033, 0.096]. Oracle-set Jaccard also increases, from 0.384 to 0.486, with difference interval [0.045, 0.164]. These paired intervals support a gain across held-out subsets; Table~\ref{tab:intervals} reports the bootstrap intervals for individual methods and paired differences. The two metrics capture complementary aspects of the output: objective value and agreement on which counties receive the allocation. The following comparisons examine how allocation quality varies across versions of MOVE.

\subsection{Ablations of allocation-sensitive acquisition}
\label{sec:components}
\begin{table}[ht]
\centering
\caption{MOVE-family ablations under the shared budget $K$. Change is the utility-ratio difference from full MOVE, computed from the reported means. Policy response measures changes in the selected sets across objectives. The variants share a predictor architecture. These point estimates do not isolate the effect of the query rule at fixed predictor weights.}
\label{tab:ablation}
\small
\begin{tabular}{@{}lrrr@{}}
\toprule
Variant & Utility ratio $\uparrow$ & Change & Policy response \\
\midrule
\textbf{\method{}} & \textbf{0.878} & --- & 0.801 \\
Without allocation sensitivity & 0.851 & $-0.027$ & 0.800 \\
Without covariance contraction & 0.860 & $-0.018$ & 0.796 \\
Without semantic descriptors & 0.852 & $-0.026$ & 0.808 \\
Variance-only acquisition & 0.859 & $-0.019$ & 0.793 \\
\bottomrule
\end{tabular}
\end{table}

\noindent\textbf{Allocation information beyond variance.}
MOVE is designed to prioritize uncertainty relevant to feasible alternatives, not uncertainty alone. The variance-only variant illustrates this distinction within the MOVE family. It reaches 0.859, compared with 0.878 for the full score (Table~\ref{tab:ablation}). This difference of 0.019 is a within-family comparison. Uncertainty in Table~\ref{tab:main} uses a separate predictor and a different score.

\noindent\textbf{Where uncertainty matters and what a query changes.}
Equation~\eqref{eq:move} pairs two quantities: $\widehat M$ weights utility directions by allocation sensitivity, while $\widehat{\Delta C}_g$ predicts the reduction associated with query $g$. The corresponding removal variants give 0.851 without sensitivity and 0.860 without contraction, versus 0.878 for MOVE.

\noindent\textbf{Conditioning the evidence model on the objective.}
Policy and source descriptors give the masked model context for interpreting a reveal. The variant without descriptors attains utility 0.852, a decrease of 0.026 from MOVE. Yet policy response is slightly higher without descriptors (0.808 versus 0.801; Table~\ref{tab:ablation}). In this comparison, greater variation in the selected sets across objectives coincides with lower utility.

Full MOVE attains higher mean utility than each of the four variants. Section~\ref{sec:learned-bridge} separately bounds how
update-consistency and prediction errors affect the score's
agreement with decision value.

\subsection{Performance across objectives and constraints}
\label{sec:heterogeneity}
\begin{figure}[!htb]
\centering
\begin{subfigure}[t]{0.485\linewidth}
\centering
\includegraphics[width=\linewidth]{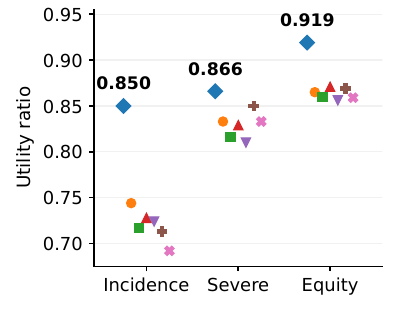}
\caption{Policy objectives}
\label{fig:by-objective}
\end{subfigure}\hfill
\begin{subfigure}[t]{0.485\linewidth}
\centering
\includegraphics[width=\linewidth]{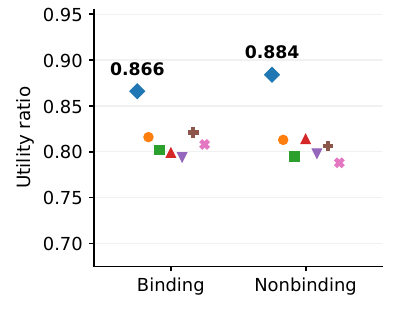}
\caption{Oracle constraint status}
\label{fig:by-constraint}
\end{subfigure}\par
\includegraphics[width=0.96\linewidth]{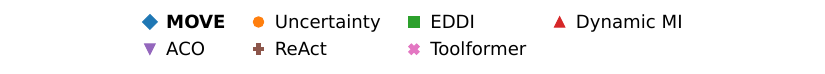}
\caption{\textbf{Allocation quality across evaluation conditions.} Both panels show MOVE and all six external acquisition baselines, with a common utility-ratio scale and budget $K$. Each objective contains 32 episodes; binding/nonbinding contains 31/65. Markers show group means for two partitions of the same test set.}
\label{fig:objectives}
\end{figure}

\noindent\textbf{Different objectives on the same county subsets.}
We test whether the aggregate advantage extends across all three objectives. 
MOVE achieves the highest mean utility ratio for each of the three objectives: 0.850 for incidence, 0.866 for severe outcomes, and 0.919 for equity (Figure~\ref{fig:objectives}\subref{fig:by-objective}).
The strongest external comparators are respectively Uncertainty (0.744), ReAct (0.850), and Dynamic MI (0.871). The positive but uneven gaps (0.106, 0.016, 0.048) show that the overall advantage extends across all three evaluated objectives. Because each objective is evaluated on the same county subsets, this comparison changes the allocation priorities while retaining the candidate setting.

\noindent\textbf{When constraints change the oracle choice.}
The evaluator labels an episode \emph{oracle-binding} when constraints change the oracle set relative to unconstrained top-four selection. This identifies cases where feasibility changes the target decision. On its 31 episodes in 21 contexts, MOVE reaches 0.866 versus 0.821 for ReAct, with paired difference interval [0.011, 0.074]. On the 65 nonbinding episodes, MOVE reaches 0.884 versus the strongest comparator's 0.814 (Dynamic MI; Figure~\ref{fig:objectives}\subref{fig:by-constraint}). Appendix Table~\ref{tab:binding} also reports higher oracle-set agreement, with Jaccard 0.472/0.493 for MOVE on the binding/nonbinding groups. MOVE improves both utility and oracle-set agreement in the two groups, with larger gains in the nonbinding group. Group membership is determined by the final oracle selection.

\begin{figure}[htbp]
\centering
\includegraphics[width=0.88\linewidth]{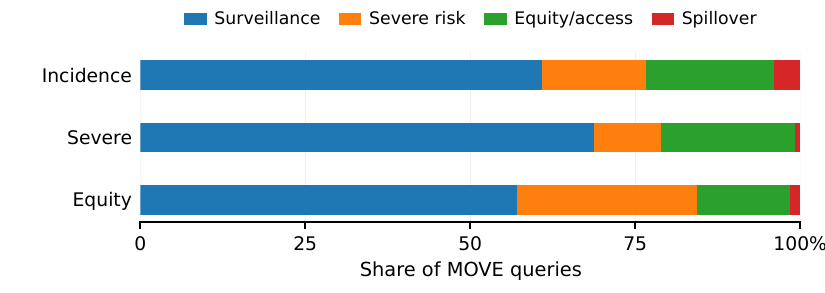}
\caption{Distribution of MOVE queries across evidence sources for each objective. Surveillance receives the largest share under all three objectives; the remaining shares vary by objective.}
\label{fig:toolmix}
\end{figure}

\subsection{Objective-conditioned query behavior}
\label{sec:behavior}
\noindent\textbf{Query allocation across objectives.}
Figure~\ref{fig:toolmix} shows how MOVE distributes queries across evidence sources. Surveillance receives the largest share under each objective, while the other shares vary. Utility and responsiveness capture different aspects of this behavior: ReAct changes its selected sets more across objectives (policy response 0.834 versus 0.801), but attains lower utility (0.811 versus 0.878). The descriptor ablation exhibits the same distinction between changes in selection and allocation quality.

\section{Related work}
\label{sec:related}
\paragraph{Evidence acquisition for a downstream decision.}
EDDI and dynamic feature selection use information about prediction targets \citep{ma2019eddi,covert2023dynamic}; target information alone need not distinguish feasible allocations. A closer rule is \citet{perets2026zeroshot}, which weights pairwise feature gains by influence on a top-$k$ frontier. Its ranking weights do not encode resource budgets or coverage quotas: a competitive pairwise exchange may be infeasible under those constraints. MOVE instead derives weights from \emph{complete feasible allocations} and combines them with joint utility-covariance changes. The resulting query weights reflect which alternative allocations satisfy the resource and coverage constraints.

Knowledge-gradient, goal-oriented design, and decision-theoretic entropy already value observations through terminal choices \citep{frazier2009kg,kandasamy2019mps,neiswanger2022decision}; ACO also supports general decision-making and nongreedy acquisition \citep{valancius2024aco}. MOVE instantiates these decision-aware objectives for constrained allocation through a finite-slate sensitivity matrix and virtual block updates. This yields a computable local score and an analysis of its relation to one-step decision value.

\Needspace{7\baselineskip}
\paragraph{Pure exploration in bandits.}
Combinatorial pure exploration also uses observations to distinguish feasible selections. In \citet{chen2014combinatorial}, an algorithm can repeatedly sample rewards from individual arms to identify the feasible subset with the largest sum of mean rewards. Transductive linear bandits separate the available measurements from the decisions under consideration \citep{fiez2019sequential}. A common unknown parameter determines both the means of noisy linear measurements and the values of the decisions. In our setting, each query reveals a previously hidden feature block once, and utility labels remain unavailable during acquisition. MOVE learns how these observations inform utility differences between feasible selections.

\paragraph{Optimization-sensitive learning and information.}
Decision-focused learning aligns \emph{training} with downstream optimization \citep{donti2017task,wilder2019melding}, using sensitivities supplied by differentiable layers \citep{amos2017optnet,agrawal2019differentiable}. Optimization-margin active learning selects training labels \citep{liu2023active}, while decision-sufficient representations characterize information that preserves optimal choices \citep{bennouna2025data,ye2026decision}. These approaches address training labels, prediction objectives, or sufficient representations. MOVE uses decision geometry at \emph{acquisition time}, weighting the predicted covariance change for each candidate--block reveal by the Hessian of feasible-allocation value.

The closest algebraic analogue is RMWorld \citep{wang2026rmworld}, which also couples task sensitivity with covariance reduction. Its weighting matrix measures the reduction in locally linearized squared rate-prediction risk under a linear-Gaussian model. MOVE instead measures sensitivity of the optimized allocation value through the covariance of feasible allocation indicators. This excludes decision-invariant directions and emphasizes utility differences among competing allocations. Recomputing the sensitivity after each observation links the next query to the updated allocation problem.

\section{Conclusion}
We introduced MOVE, an evidence-acquisition rule that values observations through utility differences between feasible allocations. By pairing predicted covariance reduction with allocation sensitivity, MOVE directs queries toward uncertainty that matters to the final decision. Our analysis preserves the score's allocation-contrast interpretation for learned updates and bounds its relation to reoptimization value through explicit contrast-restricted errors. The complete MOVE system achieved higher mean utility than the evaluated same-budget baselines under each of three objectives. All three objectives share a retrospective county allocation setting with four queries per instance and exact enumeration of feasible four-county slates among 15 candidates. While the current formulation assumes fixed objectives and constraints within each acquisition episode, its explicit link between query value and feasible alternatives motivates future work on acquisition under evolving priorities and resource availability.
\FloatBarrier

\section*{Declarations}
\paragraph{Data and evaluation.}
We use public county-level data to compare hypothetical allocations retrospectively. The analysis evaluates the utility of selected sets under the three specified objectives.

\paragraph{Reproducibility.}
Appendix~\ref{app:theory} contains assumptions and proofs. Appendix~\ref{app:benchmark} specifies public sources, preprocessing, splits, evidence masks, and utility definitions. Appendix~\ref{app:implementation} describes the algorithm, baseline implementations, and statistical protocol. Appendix~\ref{app:results} provides detailed results.

\paragraph{Use of generative AI.}
Generative AI tools were used for assistance with manuscript editing and code-related tasks. All scientific contributions, experimental design, analysis, and conclusions were developed and verified by the authors.

\FloatBarrier
\bibliographystyle{unsrtnat}
\bibliography{references}

\begin{thebibliography}{28}
\providecommand{\natexlab}[1]{#1}
\providecommand{\url}[1]{\texttt{#1}}
\expandafter\ifx\csname urlstyle\endcsname\relax
  \providecommand{\doi}[1]{doi: #1}\else
  \providecommand{\doi}{doi: \begingroup \urlstyle{rm}\Url}\fi

\bibitem[Frazier et~al.(2009)Frazier, Powell, and Dayanik]{frazier2009kg}
Peter Frazier, Warren Powell, and Savas Dayanik.
\newblock {The Knowledge-Gradient Policy for Correlated Normal Beliefs}.
\newblock \emph{INFORMS Journal on Computing}, 21\penalty0 (4):\penalty0
  599--613, 2009.
\newblock \doi{10.1287/ijoc.1080.0314}.

\bibitem[Kandasamy et~al.(2019)Kandasamy, Neiswanger, Zhang, Krishnamurthy,
  Schneider, and P{\'o}czos]{kandasamy2019mps}
Kirthevasan Kandasamy, Willie Neiswanger, Reed Zhang, Akshay Krishnamurthy,
  Jeff Schneider, and Barnab{\'a}s P{\'o}czos.
\newblock {Myopic Posterior Sampling for Adaptive Goal Oriented Design of
  Experiments}.
\newblock In \emph{Proceedings of the 36th International Conference on Machine
  Learning}, volume~97 of \emph{Proceedings of Machine Learning Research},
  pages 3222--3232. PMLR, 2019.
\newblock URL \url{https://proceedings.mlr.press/v97/kandasamy19a.html}.

\bibitem[Neiswanger et~al.(2022)Neiswanger, Yu, Zhao, Meng, and
  Ermon]{neiswanger2022decision}
Willie Neiswanger, Lantao Yu, Shengjia Zhao, Chenlin Meng, and Stefano Ermon.
\newblock {Generalizing Bayesian Optimization with Decision-theoretic
  Entropies}.
\newblock In \emph{Advances in Neural Information Processing Systems},
  volume~35, pages 21016--21029, 2022.
\newblock \doi{10.52202/068431-1528}.
\newblock URL
  \url{https://proceedings.neurips.cc/paper_files/paper/2022/hash/8451a20c5a7e0ee5671dda28f7daf7f3-Abstract-Conference.html}.

\bibitem[Ma et~al.(2019)Ma, Tschiatschek, Palla, Hern{\'a}ndez-Lobato, Nowozin,
  and Zhang]{ma2019eddi}
Chao Ma, Sebastian Tschiatschek, Konstantina Palla, Jos{\'e}~Miguel
  Hern{\'a}ndez-Lobato, Sebastian Nowozin, and Cheng Zhang.
\newblock {EDDI: Efficient Dynamic Discovery of High-Value Information with
  Partial VAE}.
\newblock In \emph{Proceedings of the 36th International Conference on Machine
  Learning}, volume~97 of \emph{Proceedings of Machine Learning Research},
  pages 4234--4243. PMLR, 2019.
\newblock URL \url{https://proceedings.mlr.press/v97/ma19c.html}.

\bibitem[Covert et~al.(2023)Covert, Qiu, Lu, Kim, White, and
  Lee]{covert2023dynamic}
Ian~Connick Covert, Wei Qiu, Mingyu Lu, Na~Yoon Kim, Nathan~J White, and Su-In
  Lee.
\newblock {Learning to Maximize Mutual Information for Dynamic Feature
  Selection}.
\newblock In \emph{Proceedings of the 40th International Conference on Machine
  Learning}, volume 202 of \emph{Proceedings of Machine Learning Research},
  pages 6424--6447. PMLR, 2023.
\newblock URL \url{https://proceedings.mlr.press/v202/covert23a.html}.

\bibitem[Valancius et~al.(2024)Valancius, Lennon, and Oliva]{valancius2024aco}
Michael Valancius, Maxwell Lennon, and Junier Oliva.
\newblock {Acquisition Conditioned Oracle for Nongreedy Active Feature
  Acquisition}.
\newblock In \emph{Proceedings of the 41st International Conference on Machine
  Learning}, volume 235 of \emph{Proceedings of Machine Learning Research},
  pages 48957--48975. PMLR, 2024.
\newblock URL \url{https://proceedings.mlr.press/v235/valancius24a.html}.

\bibitem[Bennouna et~al.(2025)Bennouna, Bennouna, Amin, and
  Ozdaglar]{bennouna2025data}
Omar Bennouna, Amine Bennouna, Saurabh Amin, and Asuman Ozdaglar.
\newblock What data enables optimal decisions? an exact characterization for
  linear optimization.
\newblock In D.~Belgrave, C.~Zhang, H.~Lin, R.~Pascanu, P.~Koniusz,
  M.~Ghassemi, and N.~Chen, editors, \emph{Advances in Neural Information
  Processing Systems}, volume 38, Main Conference, pages 166020--166049. Curran
  Associates, Inc., 2025.
\newblock \doi{10.52202/085713-5534}.
\newblock URL
  \url{https://proceedings.neurips.cc/paper_files/paper/2025/file/f2865c76810f9f702f52fd3e4150a296-Paper-Conference.pdf}.

\bibitem[Ye et~al.(2026)Ye, Amin, and {\"O}zda{\u{g}}lar]{ye2026decision}
Yuhan Ye, Saurabh Amin, and Asuman {\"O}zda{\u{g}}lar.
\newblock Learning decision-sufficient representations for linear optimization.
\newblock In Steve Hanneke and Tor Lattimore, editors, \emph{Proceedings of
  Thirty Ninth Conference on Learning Theory}, volume 336 of \emph{Proceedings
  of Machine Learning Research}, pages 6924--6975. PMLR, 29 Jun--03 Jul 2026.
\newblock URL \url{https://proceedings.mlr.press/v336/ye26a.html}.

\bibitem[Yao et~al.(2023)Yao, Zhao, Yu, Du, Shafran, Narasimhan, and
  Cao]{yao2023react}
Shunyu Yao, Jeffrey Zhao, Dian Yu, Nan Du, Izhak Shafran, Karthik Narasimhan,
  and Yuan Cao.
\newblock {ReAct: Synergizing Reasoning and Acting in Language Models}.
\newblock In \emph{International Conference on Learning Representations}, 2023.
\newblock URL \url{https://openreview.net/forum?id=WE_vluYUL-X}.

\bibitem[Schick et~al.(2023)Schick, Dwivedi-Yu, Dess{\`i}, Raileanu, Lomeli,
  Hambro, Zettlemoyer, Cancedda, and Scialom]{schick2023toolformer}
Timo Schick, Jane Dwivedi-Yu, Roberto Dess{\`i}, Roberta Raileanu, Maria
  Lomeli, Eric Hambro, Luke Zettlemoyer, Nicola Cancedda, and Thomas Scialom.
\newblock {Toolformer: Language Models Can Teach Themselves to Use Tools}.
\newblock In \emph{Advances in Neural Information Processing Systems},
  volume~36, pages 68539--68551, 2023.
\newblock \doi{10.52202/075280-2997}.
\newblock URL
  \url{https://proceedings.neurips.cc/paper/2023/hash/d842425e4bf79ba039352da0f658a906-Abstract-Conference.html}.

\bibitem[Hoerl and Kennard(1970)]{hoerl1970ridge}
Arthur~E. Hoerl and Robert~W. Kennard.
\newblock {Ridge Regression: Biased Estimation for Nonorthogonal Problems}.
\newblock \emph{Technometrics}, 12\penalty0 (1):\penalty0 55--67, 1970.
\newblock \doi{10.1080/00401706.1970.10488634}.

\bibitem[Donti et~al.(2017)Donti, Amos, and Kolter]{donti2017task}
Priya~L. Donti, Brandon Amos, and J.~Zico Kolter.
\newblock {Task-based End-to-end Model Learning in Stochastic Optimization}.
\newblock In \emph{Advances in Neural Information Processing Systems},
  volume~30, pages 5484--5494, 2017.
\newblock URL
  \url{https://proceedings.neurips.cc/paper/2017/hash/3fc2c60b5782f641f76bcefc39fb2392-Abstract.html}.

\bibitem[Wilder et~al.(2019)Wilder, Dilkina, and Tambe]{wilder2019melding}
Bryan Wilder, Bistra Dilkina, and Milind Tambe.
\newblock {Melding the Data-Decisions Pipeline: Decision-Focused Learning for
  Combinatorial Optimization}.
\newblock \emph{Proceedings of the AAAI Conference on Artificial Intelligence},
  33\penalty0 (01):\penalty0 1658--1665, 2019.
\newblock \doi{10.1609/aaai.v33i01.33011658}.
\newblock URL \url{https://ojs.aaai.org/index.php/AAAI/article/view/3982}.

\bibitem[Perets et~al.(2026)Perets, Mendelson, Vainberg, Chowers, Shen-Orr, and
  Mannor]{perets2026zeroshot}
Binyamin Perets, Natalie Mendelson, Shiran Vainberg, Yehuda Chowers, Shai
  Shen-Orr, and Shie Mannor.
\newblock {Zero-Shot Active Feature Acquisition via LLM-Elicitation}.
\newblock arXiv:2606.18933, 2026.
\newblock URL \url{https://arxiv.org/abs/2606.18933}.

\bibitem[Chen et~al.(2014)Chen, Lin, King, Lyu, and
  Chen]{chen2014combinatorial}
Shouyuan Chen, Tian Lin, Irwin King, Michael~R. Lyu, and Wei Chen.
\newblock {Combinatorial Pure Exploration of Multi-Armed Bandits}.
\newblock In \emph{Advances in Neural Information Processing Systems},
  volume~27, 2014.
\newblock URL
  \url{https://proceedings.neurips.cc/paper_files/paper/2014/file/d3ea0f3316d2da934d79b8b344eafee4-Paper.pdf}.

\bibitem[Fiez et~al.(2019)Fiez, Jain, Jamieson, and
  Ratliff]{fiez2019sequential}
Tanner Fiez, Lalit Jain, Kevin Jamieson, and Lillian Ratliff.
\newblock {Sequential Experimental Design for Transductive Linear Bandits}.
\newblock In \emph{Advances in Neural Information Processing Systems},
  volume~32, 2019.
\newblock URL
  \url{https://proceedings.neurips.cc/paper_files/paper/2019/file/8ba6c657b03fc7c8dd4dff8e45defcd2-Paper.pdf}.

\bibitem[Amos and Kolter(2017)]{amos2017optnet}
Brandon Amos and J.~Zico Kolter.
\newblock {OptNet: Differentiable Optimization as a Layer in Neural Networks}.
\newblock In \emph{Proceedings of the 34th International Conference on Machine
  Learning}, volume~70 of \emph{Proceedings of Machine Learning Research},
  pages 136--145. PMLR, 2017.
\newblock URL \url{https://proceedings.mlr.press/v70/amos17a.html}.

\bibitem[Agrawal et~al.(2019)Agrawal, Amos, Barratt, Boyd, Diamond, and
  Kolter]{agrawal2019differentiable}
Akshay Agrawal, Brandon Amos, Shane Barratt, Stephen Boyd, Steven Diamond, and
  J.~Zico Kolter.
\newblock {Differentiable Convex Optimization Layers}.
\newblock In \emph{Advances in Neural Information Processing Systems},
  volume~32, 2019.
\newblock URL
  \url{https://proceedings.neurips.cc/paper/2019/hash/9ce3c52fc54362e22053399d3181c638-Abstract.html}.

\bibitem[Liu et~al.(2025)Liu, Grigas, Liu, and Shen]{liu2023active}
Mo~Liu, Paul Grigas, Heyuan Liu, and Zuo-Jun~Max Shen.
\newblock Active learning for contextual linear optimization: A margin-based
  approach, 2025.
\newblock URL \url{https://arxiv.org/abs/2305.06584}.

\bibitem[Wang et~al.(2026)Wang, Cheng, and Huan]{wang2026rmworld}
Xiucheng Wang, Nan Cheng, and Junxi Huan.
\newblock {RMWorld: Task-Aware Radio World Models with Value-of-Information
  Guided Multi-Trial Learning for Multi-UAV Communication Control}.
\newblock arXiv:2608.20126, 2026.
\newblock URL \url{https://arxiv.org/abs/2608.20126}.

\bibitem[{Centers for Disease Control and
  Prevention}(2023{\natexlab{a}})]{cdc2024covidcases}
{Centers for Disease Control and Prevention}.
\newblock {Weekly United States COVID-19 Cases and Deaths by County -
  ARCHIVED}, 2023{\natexlab{a}}.
\newblock URL \url{https://data.cdc.gov/d/yviw-z6j5}.
\newblock Dataset yviw-z6j5. Issued 2023-06-06; accessed 2026-04-19.

\bibitem[{Centers for Disease Control and
  Prevention}(2023{\natexlab{b}})]{cdc2024vaccination}
{Centers for Disease Control and Prevention}.
\newblock {COVID-19 Vaccinations in the United States,County},
  2023{\natexlab{b}}.
\newblock URL \url{https://data.cdc.gov/d/8xkx-amqh}.
\newblock Dataset 8xkx-amqh. Updated 2023-05-12; accessed 2026-04-19.

\bibitem[{Centers for Disease Control and Prevention/Agency for Toxic
  Substances and Disease Registry/Geospatial Research, Analysis, and Services
  Program}(2024)]{atsdr2024svi}
{Centers for Disease Control and Prevention/Agency for Toxic Substances and
  Disease Registry/Geospatial Research, Analysis, and Services Program}.
\newblock {CDC/ATSDR Social Vulnerability Index 2022 Database U.S.}, 2024.
\newblock URL
  \url{https://www.atsdr.cdc.gov/place-health/php/svi/svi-data-documentation-download.html}.
\newblock 2022 county-level database. Released 2024-05-21; accessed 2026-04-19.

\bibitem[{Centers for Disease Control and Prevention}(2025)]{cdc2025places}
{Centers for Disease Control and Prevention}.
\newblock {PLACES: Local Data for Better Health, County Data, 2025 release},
  2025.
\newblock URL \url{https://data.cdc.gov/d/swc5-untb}.
\newblock 2025 release; long-format county data. Accessed 2026-04-19.

\bibitem[{National Center for Health Statistics}(2024)]{nchs2024urban}
{National Center for Health Statistics}.
\newblock {NCHS Urban-Rural Classification Scheme for Counties}, 2024.
\newblock URL
  \url{https://www.cdc.gov/nchs/data-analysis-tools/urban-rural.html}.
\newblock Documentation page dated 2024-09-17; 2023 classification. Accessed
  2026-04-19.

\bibitem[{U.S. Census Bureau}(2024)]{census2024adjacency}
{U.S. Census Bureau}.
\newblock {County Adjacency File}, 2024.
\newblock URL
  \url{https://www.census.gov/geographies/reference-files/2024/geo/county-adjacency.html}.
\newblock 2024 edition. Accessed 2026-04-19.

\bibitem[{U.S. Census Bureau}(2025)]{census2025detail}
{U.S. Census Bureau}.
\newblock {Annual County and Puerto Rico Municipio Resident Population
  Estimates by Selected Age Groups and Sex: April 1, 2020 to July 1, 2024},
  2025.
\newblock URL
  \url{https://www2.census.gov/programs-surveys/popest/datasets/2020-2024/counties/asrh/}.
\newblock Vintage 2024, CC-EST2024-AGESEX. Released 2025-06-26; accessed
  2026-04-19.

\bibitem[{U.S. Census Bureau}(2026)]{census2026total}
{U.S. Census Bureau}.
\newblock {County Population Totals and Components of Change: 2020-2025}, 2026.
\newblock URL
  \url{https://www.census.gov/data/tables/time-series/demo/popest/2020s-counties-total.html}.
\newblock Vintage 2025, CO-EST2025-POP. Released March 2026; accessed
  2026-04-19.

\end{thebibliography}
\clearpage
\appendix
\section{Analysis of the acquisition score}
\label{app:theory}
Throughout this appendix, the information state, finite nonempty feasible family $\F$, and temperature $\tau>0$ are fixed. Algebraic results apply to any symmetric covariance-change estimate. The ideal-posterior results use conditional moments from one posterior; Appendix~\ref{app:learned-bridge} analyzes arbitrary learned means and virtual updates with explicit prediction and integration errors.

\subsection{Feasible allocations, smoothing, and contrasts}
\label{app:geometry}
Write $\F=\{s_1,\ldots,s_m\}$ and let $\Delta_m$ be the probability simplex. For $H(\pi)=-\sum_j\pi_j\log\pi_j$,
\begin{equation}
 V_\tau(u)=\max_{\pi\in\Delta_m}\left\{\sum_j\pi_j u^\top s_j+\tau H(\pi)\right\}.
 \label{eq:variational}
\end{equation}
Indeed, substituting $\log\pi_j^*=u^\top s_j/\tau-\log Z(u)$ gives the objective as $\tau\log Z(u)-\tau\operatorname{KL}(\pi\|\pi^*)$. Its unique maximizer is the Gibbs distribution in Eq.~\eqref{eq:gibbs}. The entropy regularizes a distribution over complete feasible allocations. Differentiating the finite sum gives
\[
 \nabla\pi_j=\frac{\pi_j}{\tau}(s_j-\tilde s_\tau),\qquad
 \nabla V_\tau=\tilde s_\tau,\qquad
 M_\tau=\frac{1}{\tau}\sum_j\pi_j(s_j-\tilde s_\tau)(s_j-\tilde s_\tau)^\top.
\]

\begin{proof}[Proof of Proposition~\ref{prop:contrast}]
For independent $s,s'$ with the Gibbs law,
\[
 \E[(s-s')(s-s')^\top]=2\{\E[ss^\top]-\E[s]\E[s]^\top\}=2\tau M_\tau.
\]
Multiplying by $\Delta C_g$, taking the trace, and dividing by $4\tau c_g$ proves Eq.~\eqref{eq:contrast}.
For any $v$, $v^\top M_\tau v=\operatorname{Var}(v^\top s)/\tau$. Every $s\in\F$ has strictly positive Gibbs probability. The variance is therefore zero precisely when $v^\top s$ is constant on $\F$, or equivalently when $v^\top(s-s')=0$ for every pair. Since $M_\tau$ is symmetric PSD, this proves $\ker M_\tau=\mathcal D_\F^\perp$.
\end{proof}

If $P$ is the orthogonal projector onto $\mathcal D_\F$, then
\begin{equation}
 M_\tau=PM_\tau P,\qquad
 \tr(M_\tau\Delta C_g)=\tr(M_\tau P\Delta C_gP).
 \label{eq:projection}
\end{equation}
Thus only the covariance change projected onto allocation contrasts contributes. The relevance of differences between feasible optima is consistent with sufficient-data geometry for linear optimization \citep{bennouna2025data,ye2026decision}; Eq.~\eqref{eq:projection} states how this geometry enters the present smooth acquisition score.

For fixed-size slates, $\mathbf1\in\mathcal D_\F^\perp$. More generally, if $As=b$ for \emph{every} $s\in\F$, then $\operatorname{range}(A^\top)\subseteq\ker M_\tau$. These equalities must hold throughout $\F$. An observation of a common factor can still be useful through its correlation with allocation contrasts; its weight is determined by the projected covariance change in Eq.~\eqref{eq:projection}.

\paragraph{Calculation for the two-candidate separation.}
For the one-query construction in Table~\ref{tab:variance-separation}, let $e_1=(1,0)^\top$, $e_2=(0,1)^\top$, $\mathbf1=(1,1)^\top$, and $d=e_1-e_2=(1,-1)^\top$. The known offset is $u_0>a+b$ and the independent signs have amplitudes $0<b<a$. Hence $\mu=u_0\mathbf1$ and
\[
 C=a^2\mathbf1\mathbf1^\top+b^2dd^\top,\qquad
 \Delta C_A=a^2\mathbf1\mathbf1^\top,\qquad
 \Delta C_B=b^2dd^\top.
\]
Revealing $A$ leaves covariance $b^2dd^\top$; revealing $B$ leaves covariance $a^2\mathbf1\mathbf1^\top$. Neither remaining covariance depends on the observed sign, so these are exact expected covariance reductions. Total-variance acquisition prefers $A$ because $\tr(\Delta C_A)=2a^2>2b^2=\tr(\Delta C_B)$.

Initially both candidates have mean $u_0$. After observing $A$, their means are both $u_0+A$, whose maximum has expectation $u_0$; thus the exact one-step decision value is zero. After observing $B$, their means are $u_0+B$ and $u_0-B$, whose maximum is $u_0+|B|=u_0+b$; thus the decision value is $b$. The unknown common shift does not prevent identification of the better candidate after $B$ is revealed.

At the initial tie, the two feasible allocations have Gibbs weights $1/2$, giving $M_\tau=dd^\top/(4\tau)$. Since $d^\top\mathbf1=0$ and $d^\top d=2$, the unit-cost ideal MOVE scores are
\[
 \frac12\tr(M_\tau\Delta C_A)=0,\qquad
 \frac12\tr(M_\tau\Delta C_B)=\frac{b^2}{2\tau}>0.
\]
In this construction, ideal MOVE agrees with exact one-step decision value, while total variance reverses the query ordering. The analytical comparison isolates the weighting criterion under identical exact beliefs.

\subsection{Local information value}
\label{app:voiproof}
Assume $u^\star$ has finite conditional second moments and define
\[
 \mu=\E[u^\star\mid\I],\quad \mu_g^+=\E[u^\star\mid\I,Y_g],\quad
 \delta_g=\mu_g^+-\mu.
\]
The tower property and law of total covariance give
\begin{equation}
 \E[\delta_g\mid\I]=0,\qquad
 C-\E[C_g^+\mid\I]=\E[\delta_g\delta_g^\top\mid\I]=\Delta C_g\succeq0.
 \label{eq:totalcov}
\end{equation}
Positive semidefiniteness in Eq.~\eqref{eq:totalcov} applies to the response-averaged posterior reduction. The implemented estimator imposes this structure by projection; Appendix~\ref{app:learned-bridge} analyzes its agreement with learned mean updates.

\paragraph{Hard decision value and Bayes regret.}
For $V_0(u)=\max_{s\in\F}u^\top s$, define the conditional Bayes decision regret
\begin{equation}
 R(\I)=\E[V_0(u^\star)\mid\I]-V_0(\mu).
 \label{eq:bayesregret}
\end{equation}
The first term is the expected value of an oracle that knows $u^\star$; the second is the best value available from the current posterior mean. Iterated expectation cancels the oracle term before and after a query, giving $\mathrm{VOI}_0(g\mid\I)=R(\I)-\E[R(\I,Y_g)\mid\I]$. Thus one-step information value equals the expected reduction in conditional decision regret.

\begin{proof}[Proof of Proposition~\ref{prop:localvoi}]
Taylor's theorem at $\mu$ gives
\[
 V_\tau(\mu+\delta_g)=V_\tau(\mu)+\nabla V_\tau(\mu)^\top\delta_g
 +\tfrac12\delta_g^\top M_\tau(\mu)\delta_g+R_g,
\]
where $|R_g|\leq L_3\|\delta_g\|_2^3/6$. The conditional expectation of the linear term is zero. The expected quadratic term is
\[
 \E[\delta_g^\top M_\tau(\mu)\delta_g\mid\I]
 =\tr\!\left(M_\tau(\mu)\E[\delta_g\delta_g^\top\mid\I]\right)
 =\tr(M_\tau(\mu)\Delta C_g).
\]
Subtracting $V_\tau(\mu)$ and bounding $|\E[R_g\mid\I]|$ proves the proposition.
\end{proof}

\paragraph{Explicit regularity for a finite family.}
If $D=\max_{s,s'\in\F}\|s-s'\|_2$, then
\begin{equation}
 \|M_\tau(u)\|_{\mathrm{op}}\leq\frac{D^2}{4\tau},\qquad
 \|M_\tau(u)-M_\tau(v)\|_{\mathrm{op}}\leq\frac{D^3}{\tau^2}\|u-v\|_2.
 \label{eq:regularity}
\end{equation}
The first inequality follows because the range of $w^\top s$ has width at most $D$ for unit $w$, and its variance is at most one quarter of the squared width. For the second, the third derivative of $V_\tau$ applied to three directions is their third centered Gibbs moment divided by $\tau^2$. Each centered indicator has norm at most $D$. This bounds the trilinear operator norm by $D^3/\tau^2$; integrating along the segment from $u$ to $v$ gives Eq.~\eqref{eq:regularity}. Thus $L_3=D^3/\tau^2$ is a valid global bound. It becomes loose as the temperature decreases.

\subsection{An exact divergence identity and smoothing error}
\label{app:divergence}
For finite vectors $\mu,\nu$, define the Bregman divergence
\[
 D_{V_\tau}(\nu,\mu)=V_\tau(\nu)-V_\tau(\mu)-\nabla V_\tau(\mu)^\top(\nu-\mu).
\]
Writing $\pi_\mu=\pi_\tau(\cdot;\mu)$, direct substitution of the Gibbs probabilities gives
\begin{equation}
 D_{V_\tau}(\nu,\mu)=\tau\operatorname{KL}(\pi_\mu\|\pi_\nu).
 \label{eq:kl}
\end{equation}
Taking $\nu=\mu_g^+$ and using the mean martingale property yields
\begin{equation}
 \mathrm{VOI}_\tau(g)=\E[D_{V_\tau}(\mu_g^+,\mu)\mid\I]
 =\tau\E[\operatorname{KL}(\pi_\mu\|\pi_{\mu_g^+})\mid\I].
 \label{eq:voi-kl}
\end{equation}
The KL divergence is directed from current to updated Gibbs weights. These distributions arise from the entropy-smoothed optimization problem, and their divergence gives the value whose local expansion yields the trace score.

To relate this analysis to the hard final decision, let $m=|\F|$. Factoring the largest exponential out of Eq.~\eqref{eq:gibbs} gives
\[
 0\leq V_\tau(u)-V_0(u)\leq\tau\log m.
\]
Set $h(u)=V_\tau(u)-V_0(u)$. Since $h\in[0,\tau\log m]$,
\[
 |\mathrm{VOI}_\tau(g)-\mathrm{VOI}_0(g)|
 =|\E[h(\mu_g^+)\mid\I]-h(\mu)|\leq\tau\log m.
\]
Consequently,
\begin{equation}
 \left|\mathrm{VOI}_0(g)-\tfrac12\tr(M_\tau(\mu)\Delta C_g)\right|
 \leq\tau\log m+\frac{L_3}{6}\E[\|\delta_g\|_2^3\mid\I].
 \label{eq:hardvoi}
\end{equation}
The bound separates smoothing error from Taylor remainder. Decreasing $\tau$ reduces the first term but can increase the Hessian regularity constant in the second.

\subsection{Exact query ranking for two feasible allocations}
\label{app:twoslate}
For $\delta=d^\top\mu$, $\sigma_g=\sqrt{q_g}>0$, and the standard normal density $\phi$ and cdf $\Phi$, the hard information value is
\begin{equation}
 \mathrm{VOI}_0(g)=\sigma_g\phi(|\delta|/\sigma_g)-|\delta|\Phi(-|\delta|/\sigma_g),
 \label{eq:normalvoi}
\end{equation}
with continuous extension zero at $\sigma_g=0$.

\begin{proof}[Proof of Proposition~\ref{prop:twoslate}]
Let $\sigma_g=\sqrt{q_g}$. The hard value is $V_0(\mu)=s_b^\top\mu+(\delta)_+$, where $(x)_+=\max(x,0)$. The expected change in its linear term is zero. Integrating the positive part of a normal variable gives Eq.~\eqref{eq:normalvoi} for $\sigma_g>0$. To obtain that expression, use $\E[(\delta+\sigma Z)_+]=\sigma\phi(\delta/\sigma)+\delta\Phi(\delta/\sigma)$ and subtract $(\delta)_+$. The continuous extension at $\sigma=0$ is zero, and differentiation with respect to $\sigma>0$ gives $\phi(|\delta|/\sigma)>0$. Thus exact VOI increases strictly with $q_g$.

For the two-slate Gibbs law, $\rho=\pi_\tau(s_a;\mu)=(1+e^{-\delta/\tau})^{-1}$ and
\[
 M_\tau=\frac{\rho(1-\rho)}{\tau}dd^\top,\qquad
 a_g=\frac{\rho(1-\rho)}{2\tau c}q_g.
\]
The prefactor is positive and does not depend on the query. The two criteria therefore induce the same ordering, including ties.
\end{proof}

The Gaussian positive-part calculation also appears in knowledge-gradient analysis \citep{frazier2009kg}. Jointly Gaussian utilities and linear-Gaussian observations satisfy the update assumption. Proposition~\ref{prop:twoslate} concerns one-step ranking with exactly two feasible allocations, equal query costs, and Gaussian posterior-mean contrast updates.

\subsection{Error in the estimated score}
\label{app:scoreerror}
Let $M=M_\tau(\mu)$, $a_g=\tr(M\Delta C_g)/(2c_g)$, and $\widehat a_g=\tr(\widehat M\widehat{\Delta C}_g)/(2c_g)$. If the Frobenius-norm errors obey $\|\widehat M-M\|_F\leq\epsilon_M$ and $\|\widehat{\Delta C}_g-\Delta C_g\|_F\leq\epsilon_{C,g}$, then
\begin{equation}
 |\widehat a_g-a_g|\leq
 \frac{\epsilon_M\|\Delta C_g\|_F+\epsilon_{C,g}\|M\|_F+\epsilon_M\epsilon_{C,g}}{2c_g}.
 \label{eq:scoreerror}
\end{equation}
Expand $(M+E_M)(\Delta C_g+E_{C,g})-M\Delta C_g$ and apply the Frobenius trace inequality to the three terms. Symmetry justifies using $\tr(AB)$ in place of $\tr(A^\top B)$. If this bound is at most $\epsilon$ for all legal queries and $\widehat g\in\argmax_g\widehat a_g$, then
\[
 a_{g^*}\leq\widehat a_{g^*}+\epsilon\leq\widehat a_{\widehat g}+\epsilon\leq a_{\widehat g}+2\epsilon,
\]
where $g^*\in\argmax_g a_g$. This controls selection loss relative to the ideal trace criterion. The score error includes errors in the moments, virtual integration, and PSD projection.

\subsection{Learned-score approximation of reoptimization value}
\label{app:learned-bridge}
Fix the current information state, a finite nonempty feasible family $\F$, a temperature $\tau>0$, and positive query costs. All expectations below are conditional on this state. $Q_g$ is the probability measure represented by the numerical reveal rule: its weights are nonnegative and sum to one. It may be a point mass or a finite weighted collection of virtual responses. The learned update $\hat\mu_g^+(y)=\hat\mu_\theta(\I,y)$ and projected matrix $\widehat{\Delta C}_g$ are arbitrary model outputs with the stated finite moments. When $Q_g$ is random, the first bound is conditional on its realization.

\paragraph{Exact reoptimization identity for learned means.}
Let $\bar s=\tilde s_\tau(\hat\mu)$ and $z_g(y)=\hat\mu_g^+(y)-\hat\mu$. The current Gibbs distribution is feasible for the variational problem in Eq.~\eqref{eq:variational} after any update. Its objective at $\hat\mu+z_g$ is $V_\tau(\hat\mu)+\bar s^\top z_g$. Thus
\[
 f_g(y)=V_\tau(\hat\mu_g^+(y))-V_\tau(\hat\mu)-\bar s^\top z_g(y)
\]
is the gain from reoptimizing the smooth allocation distribution relative to retaining its current weights. By Eq.~\eqref{eq:kl}, $f_g(y)=\tau\mathrm{KL}(\pi_{\hat\mu}\|\pi_{\hat\mu_g^+(y)})\geq0$ pointwise, proving Eq.~\eqref{eq:learned-recourse}. The identity holds pointwise and permits nonzero mean drift. The \emph{uncentered} predicted smooth-value change equals
\[
 \E_{Q_g}[V_\tau(\hat\mu_g^+)-V_\tau(\hat\mu)]
 =c_gJ_g+\bar s^\top\E_{Q_g}z_g.
\]
This distinguishes reoptimization value from drift in the predicted value of an unchanged allocation. Under coherent posterior updates and the actual response law the drift vanishes, recovering the ideal smooth VOI identity. For general learned updates, $J_g$ measures reoptimization value under the virtual-response measure $Q_g$.

\paragraph{Proof of the learned-score bound.}
Let $P$ be the orthogonal projector onto $\mathcal D_\F$ and $N=I-P$. For any $v\in\ker P$, $s^\top v$ is constant across $s\in\F$. Consequently $V_\tau(x+v)=V_\tau(x)+s_0^\top v$ for any $s_0\in\F$, while Gibbs weights and the Hessian do not change. Linear terms cancel from the Bregman difference, so $f_g(y)=D_{V_\tau}(\hat\mu+Pz_g(y),\hat\mu)$. Taylor expansion only along the projected update gives
\[
 f_g(y)=\tfrac12 z_g(y)^\top\widehat M z_g(y)+r_g(y),\qquad
 |r_g(y)|\leq\tfrac{L_3}{6}\|Pz_g(y)\|_2^3.
\]
The finite-family bound in Eq.~\eqref{eq:regularity} permits $L_3=D_\F^3/\tau^2$. Taking the $Q_g$ expectation, subtracting $c_g\widehat a_g$, and using $\widehat M=P\widehat MP$ yields
\[
 c_g(J_g-\widehat a_g)
 =\tfrac12\tr\!\left(\widehat M P(S_g-\widehat{\Delta C}_g)P\right)+\E_{Q_g}r_g.
\]
The Frobenius trace inequality proves Eq.~\eqref{eq:learned-score-bound}. Here $S_g=\E_{Q_g}[z_gz_g^\top]$ is the \emph{uncentered second moment}, including the contribution of mean drift. The bound depends on its disagreement with the implemented contraction after projection onto allocation contrasts.

\paragraph{Proof of the true-decision-value bound.}
Let $\mathbb P_g$ be the actual conditional response law. Define true means $\mu=\E[u^\star\mid\I]$, $\mu_g^+(y)=\E[u^\star\mid\I,Y_g=y]$ from one underlying joint distribution. Define
\[
 \xi_g=\left|\E_{Q_g}f_g(Y_g)-\E_{\mathbb P_g}f_g(Y_g)\right|,
 \quad e_0=\|P(\hat\mu-\mu)\|_2,
 \quad e_g=\E_{\mathbb P_g}\|P(\hat\mu_g^+-\mu_g^+)\|_2.
\]
Assume these quantities are finite. Set $h(v)=V_\tau(v)-\bar s^\top v$. Its gradient is $\tilde s_\tau(v)-\bar s$, a difference of two points in $\operatorname{conv}(\F)$, so it lies in $\mathcal D_\F$ with norm at most $D_\F$. Hence
\[
 |h(v)-h(w)|\leq D_\F\|P(v-w)\|_2.
\]
Since the \emph{true} posterior mean has zero expected update,
\[
 \mathrm{VOI}_\tau(g)=\E_{\mathbb P_g}[h(\mu_g^+)-h(\mu)].
\]
Comparing this expression to $\E_{\mathbb P_g}[h(\hat\mu_g^+)-h(\hat\mu)]$ incurs at most $D_\F(e_0+e_g)$. Changing the response measure to $Q_g$ incurs $\xi_g$. Finally, the smoothing bound in Appendix~\ref{app:divergence} and Eq.~\eqref{eq:learned-score-bound} give Eq.~\eqref{eq:learned-true-voi}. The true conditional means define the decision-value target, and the errors $e_0,e_g$ quantify its difference from the learned predictions.

For $b_g=\mathrm{VOI}_0(g)/c_g$, $g^\star\in\argmax_g b_g$, and $\widehat g\in\argmax_g\widehat a_g$,
\[
 b_{g^\star}-b_{\widehat g}
 \leq B_{g^\star}+\widehat a_{g^\star}-\widehat a_{\widehat g}+B_{\widehat g}
 \leq B_{g^\star}+B_{\widehat g}.
\]
In particular the loss is at most $2B$ when all $B_g\leq B$. A score gap larger than the sum of the relevant error bounds certifies that the preferred query retains its ordering for true one-step VOI per cost. The ordering certificate is conditional on the stated one-step error bounds.

\paragraph{PSD projection and update consistency.}
The theorem uses the projected matrix from Eq.~\eqref{eq:virtual}. Projection also satisfies the following full-matrix Frobenius bound. Let $A$ be the symmetric unprojected update, $A_+=\Pi_{\succeq0}(A)$, and let $S\succeq0$ (in particular, $S=S_g$). Writing $N=A-A_+\preceq0$, with $\tr(A_+N)=0$, gives
\[
 \|A-S\|_F^2-\|A_+-S\|_F^2
 =\|N\|_F^2-2\tr(SN)\geq0.
\]
Clipping therefore reduces or preserves the full-matrix Frobenius distance to $S$. The score bound separately uses the contrast-restricted mismatch of the projected matrix; query ordering is governed by that mismatch and the other error terms.

\paragraph{From a query to the learned terminal decision.}
Let $\hat s_0\in\argmax_{s\in\F}\hat\mu^\top s$ and $\hat s_g^+(y)\in\argmax_{s\in\F}\hat\mu_g^+(y)^\top s$. Under the actual law, define the one-reveal gain of the learned terminal rule by
\[
 A_g=\E_{\mathbb P_g}[(\mu_g^+)^\top\hat s_g^+]-\mu^\top\hat s_0.
\]
If $r_0=V_0(\mu)-\mu^\top\hat s_0$ and $r_g^+(y)=V_0(\mu_g^+(y))-(\mu_g^+(y))^\top\hat s_g^+(y)$, then $A_g=\mathrm{VOI}_0(g)+r_0-\E_{\mathbb P_g}r_g^+$. Optimality for the predicted utilities gives $0\leq r_0\leq D_\F e_0$ and $0\leq\E r_g^+\leq D_\F e_g$. Therefore
\[
 \left|\frac{A_g}{c_g}-\widehat a_g\right|
 \leq B_g+\frac{D_\F(e_0+e_g)}{c_g}.
\]
The extension bounds the learned terminal decision using the same prediction and integration errors as the query-value analysis.

\FloatBarrier

\clearpage
\section{Public-data aggregation and allocation suite}
\label{app:benchmark}
\begingroup
\setlength{\intextsep}{8pt}
\renewcommand{\arraystretch}{1.05}
\subsection{Allocation instances and data splits}
The allocation suite combines the public releases in Table~\ref{tab:sources} \citep{cdc2024covidcases,cdc2024vaccination,atsdr2024svi,cdc2025places,nchs2024urban,census2024adjacency,census2025detail,census2026total}. Each allocation instance specifies evidence groups, an initial mask, a utility objective, and resource and coverage constraints. County subsets lie within a Census region and may span several states. Construction uses seed 20260424.

\begin{table}[H]
\centering
\caption{Data splits. Rows count county--policy pairs; county and state counts are unique within each split. The total state count is taken over the union of splits.}
\label{tab:inventory}
\small
\begin{tabular}{lrrrrr}
\toprule
Split & Contexts & Episodes & Rows & Counties & States/equivalents \\
\midrule
Train & 48 & 144 & 2160 & 478 & 27 \\
Development & 16 & 48 & 720 & 158 & 18 \\
Test & 32 & 96 & 1440 & 324 & 17 \\
\midrule
Total & 96 & 288 & 4320 & 960 & 50 \\
\bottomrule
\end{tabular}
\end{table}

A base context comprises 15 counties and a reference week. Its three policy objectives yield three episodes, giving 288 episodes, 1440 county--context slots, and 4320 county--policy rows overall. Counties may recur within their assigned split and are disjoint across splits. Reference weeks span 2020-W50 through 2022-W06. All 96 held-out instances in Table~\ref{tab:inventory} are evaluated.

\subsection{Geographic coverage}
\begin{table}[H]
\centering
\caption{Cross-split geographic overlap. Counties are disjoint across splits; shared states are listed.}
\label{tab:overlap}
\small
\begin{tabular}{lrrl}
\toprule
Split pair & Shared counties & Number of states & State identifiers \\
\midrule
Train--development & 0 & 8 & LA, MO, ND, NJ, NM, OK, OR, RI \\
Train--test & 0 & 4 & ND, NJ, PA, WI \\
Development--test & 0 & 2 & ND, NJ \\
\bottomrule
\end{tabular}
\end{table}

Each Census region contributes 12 training, four development, and eight test contexts. Table~\ref{tab:cells} groups contexts by population and rurality: the small-population threshold is 180,000, and the rurality threshold is 0.60 on the score derived from NCHS codes 1--6.

\begin{table}[H]
\centering
\caption{Context counts by rurality and population size.}
\label{tab:cells}
\small
\begin{tabular}{lrrrr}
\toprule
Split & Rural, small & Rural, non-small & Nonrural, small & Nonrural, non-small \\
\midrule
Train & 12 & 0 & 12 & 24 \\
Development & 3 & 0 & 4 & 9 \\
Test & 8 & 0 & 8 & 16 \\
Total & 23 & 0 & 24 & 49 \\
\bottomrule
\end{tabular}
\end{table}

\subsection{Queryable evidence and initial masks}
\label{app:evidence}
\begin{table}[ht]
\centering
\caption{The four evidence blocks available to acquisition, containing 14 fields. Outcome labels are reserved for supervision and evaluation.}
\label{tab:features}
\small
\begin{tabularx}{\linewidth}{@{}l r Y@{}}
\toprule
Block & Fields & Names \\
\midrule
Surveillance & 5 & \path{cases_recent_per100k}, \path{cases_lag_1}, \path{cases_lag_2}, \path{cases_trend_2w}, \path{cases_trend_delay_1w} \\
Severe vulnerability & 4 & \path{deaths_recent_per100k}, \path{deaths_lag_1}, \path{pct_age_65_plus}, \path{chronic_rate_pct} \\
Equity/access & 3 & \path{svi_overall}, \path{access_gap}, \path{vaccination_gap_pct} \\
Spatial spillover & 2 & \path{neighbor_case_pressure}, \path{neighbor_count} \\
\bottomrule
\end{tabularx}
\end{table}
We compute the two surveillance trend features as follows.
\begin{align}
 \text{cases\_trend\_2w}
 &=\text{cases\_recent\_per100k}-\tfrac12(\text{cases\_lag\_1}+\text{cases\_lag\_2}),\\
 \text{cases\_trend\_delay\_1w}
 &=\text{cases\_lag\_1}-\text{cases\_lag\_2}.
 \label{eq:trends}
\end{align}

The initial mask exposes one block per county. Mask seed 13, the context identifier, and county FIPS determine an ordering that cycles through the four blocks, giving counts 4/4/4/3. Each context therefore starts with 15 visible and 45 hidden candidate--block slots. Its three objectives share the mask. Queries reveal previously hidden slots without replacement, leaving $15+K$ observed slots after acquisition.

Inference uses observed evidence, its mask, and public constraint metadata. Selection costs and quota-membership flags remain visible even when their underlying evidence blocks are hidden, so a flag may disclose partial information about an attribute. Target-normalization columns, future outcomes, oracle utilities, and binding flags are available only to the evaluator.

\subsection{Policy utility and feasible allocations}
For public costs $a$, resource budget $\beta_p$, quota-membership vector $q_p$, and quota $h_p$, the feasible family is
\begin{equation}
 \F_p=\{s\in\{0,1\}^{15}:\mathbf1^\top s=4,\ a^\top s\leq\beta_p,\ q_p^\top s\geq h_p\}.
 \label{eq:feasible}
\end{equation}
Incidence and equity require at least one and two high-vulnerability counties, respectively; severe-outcome allocation requires at least two counties with high older-adult shares. Quota membership is public even when the corresponding evidence block is masked. These constraints remain fixed throughout acquisition.

For a context, let $z_{ij}$ denote the value of utility attribute $j$ for county $i$, and let $\bar z_{ij}$ denote its within-context min--max normalization. For nonconstant attributes,
\[
 \bar z_{ij}=\frac{z_{ij}-\min_{i'}z_{i'j}}{\max_{i'}z_{i'j}-\min_{i'}z_{i'j}},\qquad
 u_{i,p}^\star=\sum_j w_{pj}\bar z_{ij}.
\]
Table~\ref{tab:utilityweights} gives the weights. Constant public utility components, including vaccination-gap and rurality columns, are assigned zero. This within-context normalization defines the evaluation target; model inputs use the scaling described below.

\begin{table}[ht]
\centering
\caption{Utility weights by objective. Columns sum to one, and zero weights omit an attribute. Future cases and deaths are evaluator-only outcome labels at test time.}
\label{tab:utilityweights}
\small
\begin{tabular}{lrrr}
\toprule
Attribute & Incidence & Severe outcomes & Equity \\
\midrule
\path{future_cases_2w} & 0.55 & 0.20 & 0.35 \\
\path{future_deaths_2w} & 0.10 & 0.45 & 0.10 \\
\path{vaccination_gap_pct} & 0.20 & 0.00 & 0.10 \\
\path{neighbor_case_pressure} & 0.10 & 0.00 & 0.00 \\
\path{svi_overall} & 0.05 & 0.05 & 0.25 \\
\path{pct_age_65_plus} & 0.00 & 0.15 & 0.00 \\
\path{chronic_rate_pct} & 0.00 & 0.10 & 0.00 \\
\path{access_gap} & 0.00 & 0.05 & 0.15 \\
\path{rurality} & 0.00 & 0.00 & 0.05 \\
\bottomrule
\end{tabular}
\end{table}

\begin{table}[H]
\centering
\caption{Coverage constraints; all policies select four counties. Cost vectors and resource budgets are supplied per episode.}
\label{tab:policyconstraints}
\small
\begin{tabular}{lll}
\toprule
Policy & Public membership flag & Minimum count \\
\midrule
Incidence & \path{high_svi} & 1 \\
Severe outcomes & \path{high_age65} & 2 \\
Equity & \path{high_svi} & 2 \\
\bottomrule
\end{tabular}
\end{table}
The final evaluator enumerates the size-four combinations, applies the supplied budget and quota filters, and maximizes summed utility over the remaining slates. It uses predicted utility for a method's decision and private target utility for the oracle. Oracle-binding status is an evaluator-side slice label based on whether constrained and unconstrained oracle slates differ. 

\subsection{Public sources and preprocessing}
\begin{table}[H]
\centering
\caption{Public sources and release versions used in the allocation suite.}
\label{tab:sources}
\small
\begin{tabularx}{\linewidth}{@{}>{\raggedright\arraybackslash}p{0.29\linewidth}Y@{}}
\toprule
Source & Data product and role \\
\midrule
CDC county COVID-19 records & Historical case/death records covering 2020--May 2023; weekly surveillance and future-outcome targets. \\
CDC county vaccination & Historical county vaccination records transformed to weekly vaccination-gap features. \\
CDC/ATSDR SVI & 2022 Social Vulnerability Index; county vulnerability and access-related attributes. \\
CDC PLACES & County release 2025; chronic-condition features. \\
NCHS urban--rural codes & 2023 county classification; rurality features and stratification. \\
Census population totals & 2020--2025 product, registry file \path{co-est2025-pop.xlsx}; population denominators. \\
Census population characteristics & 2020--2024 product, registry file \path{cc-est2024-agesex-all.csv}; older-adult shares. \\
Census county adjacency & 2024 adjacency product; neighboring-county evidence. \\
\bottomrule
\end{tabularx}
\end{table}
The harmonized panel includes the District of Columbia, excludes Puerto Rico and territories, and omits Connecticut because its county-equivalent identifiers could not be matched consistently across the joined releases.

Preprocessing standardizes FIPS, joins static attributes, and retains records with valid regions and positive populations. Public features are median-imputed in the master table; lagged case and death values retain missingness indicators. Model inputs use \texttt{log1p} for nonnegative skewed features, \texttt{asinh} for signed trends, and identity transforms for bounded attributes. The subsequent median/IQR scaling is fitted on training data.

\paragraph{Evaluation period.}
Dynamic reference weeks span 2020-W50 to 2022-W06 and are paired with the later static releases in Table~\ref{tab:sources}. The resulting evaluation compares retrospective allocations on a fixed data assembly. Future two-week outcomes provide supervision and evaluation targets; acquisition accesses only the evidence in Table~\ref{tab:features}.
\FloatBarrier
\endgroup

\clearpage
\section{Implementation and evaluation details}
\label{app:implementation}
\begingroup
\setlength{\parskip}{1pt}
\setlength{\intextsep}{8pt}
\setlength{\abovedisplayskip}{7pt}
\setlength{\belowdisplayskip}{7pt}
\setlength{\abovedisplayshortskip}{4pt}
\setlength{\belowdisplayshortskip}{5pt}
\renewcommand{\arraystretch}{1.04}
\subsection{Masked utility model and acquisition}
\label{app:model}
\paragraph{Model and training objective.}
The frozen \path{e5-mistral-7b-instruct} encoder represents policy and source descriptions. Trainable projections combine these representations with observed candidate--block values, explicit masks, missing-block embeddings, and public metadata. The model predicts hidden measurements, the utility mean $\hat\mu_\theta\in\R^{15}$ and the utility covariance $C_\theta=D_\theta+L_\theta L_\theta^\top$, where $D_{\theta,ii}=\softplus(\eta_i)+10^{-6}$ and $L_\theta\in\R^{15\times4}$. The four columns of $L_\theta$ capture shared variation across counties. The diagonal term allows additional county-specific variance, so the rank restriction applies only to the shared component.

For training episode $t$, we sample a mask with observed blocks $O$ and hidden blocks $H$. Writing $x_{t,O}$ and $x_{t,H}$ for the corresponding measurements and $p_t$ for the objective, we jointly train the utility and evidence predictions by minimizing the conditional negative log-likelihood
\[
  \mathcal L(\theta)=-\E_{t,O}\!\left[
    \log q_\theta\!\left(u_t^\star,x_{t,H}\mid x_{t,O},p_t\right)
  \right].
\]
The mask and public metadata are implicit in the conditioning inputs. We use batches of eight episodes, train for up to 20 epochs, and select the model on the development set.

\paragraph{Temperature.}
At each observed state, we compute the standard deviation of the predicted utilities across the $n$ candidates and set
\[
  \tau=\clip\!\left(0.35\,\operatorname{sd}(\hat\mu_\theta(\I_k)),\,0.035,\,0.12\right).
\]
Here $\clip(x,l,h)=\min\{h,\max\{l,x\}\}$. We hold $\tau$ fixed when differentiating $V_\tau$ and comparing all legal queries at that state. We recompute it after each real reveal before scoring the next set of queries.

\paragraph{Virtual covariance evaluation.}
We use a single point for each query $g$. Let $\hat y_g$ denote the predicted mean of the hidden block given $\I_k$. We insert $\hat y_g$ into a temporary copy of the input, mark the block as observed and run the same model again. Thus the numerical expectation in Eq.~\eqref{eq:virtual} is
\[
  \widehat{\E}_g C_\theta(\I_k,Y_g)=C_\theta(\I_k,\hat y_g).
\]
In the notation of Section~\ref{sec:learned-bridge}, $Q_g$ is a point mass at $\hat y_g$. We symmetrize the estimated reduction and project it onto the positive-semidefinite cone. The temporary copy is discarded. Only the chosen query reveals stored measurements and consumes budget.

\begin{algorithm}[H]
\centering
\caption{MOVE for $K$ unit-cost queries}
\label{alg:move}
\small
\begin{tabularx}{\linewidth}{@{}r@{\quad}Y@{}}
\toprule
\multicolumn{2}{@{}l}{\textbf{Input}\quad Initial state $\I_0$, feasible family $\F$, trained model $\theta$, $K\leq|\G(\I_0)|$}\\
\midrule
1 & \textbf{for} $k=0,\ldots,K-1$ \textbf{do}\\
2 & \quad Predict $\hat\mu_\theta(\I_k), C_\theta(\I_k)$ and set $\tau$ as in Appendix~\ref{app:model}.\\
3 & \quad Form $\widehat M=M_\tau(\hat\mu_\theta(\I_k))$ using Eq.~\eqref{eq:sensitivity}.\\
4 & \quad \textbf{for each} $g\in\G(\I_k)$ \textbf{do}\\
5 & \qquad Evaluate the updated covariance at the predicted block mean $\hat y_g$.\\
6 & \qquad Compute $\widehat{\Delta C}_g$ by Eq.~\eqref{eq:virtual} and $\widehat a_g$ by Eq.~\eqref{eq:move}.\\
7 & \quad \textbf{end for}\\
8 & \quad Query $g_k\in\argmax_{g\in\G(\I_k)}\widehat a_g$ and update $\I_{k+1}$ with the observed block.\\
9 & \textbf{end for}\\
10 & \textbf{return} the allocation in Eq.~\eqref{eq:final} by exact enumeration.\\
\bottomrule
\end{tabularx}
\end{algorithm}
\FloatBarrier

\clearpage
\subsection{Baselines and shared evaluation protocol}
\label{app:baselines}
Acquisition methods share the candidate--block interface, initial information, query budget, and exact final solver. Ridge and DFL use only initial evidence (Table~\ref{tab:baselineroles}).

\begin{table}[H]
\centering
\caption{Predictor and acquisition roles in the evaluation.}
\label{tab:baselineroles}
\small
\begin{tabularx}{\linewidth}{@{}p{0.25\linewidth}Y@{}}
\toprule
Method & Implementation role \\
\midrule
Ridge plug-in & Supervised utility prediction from the initial evidence. \\
DFL plug-in & Decision-focused utility prediction from the initial evidence. \\
Uncertainty & Mean feature variance by block type and a ridge utility predictor. \\
EDDI & Generative information acquisition over grouped evidence. \\
Dynamic MI & Conditional-information selection of candidate--block queries. \\
ACO & Acquisition-conditioned nongreedy policy over the block interface. \\
ReAct & Language-model observe/query routing over legal evidence blocks. \\
Toolformer & Language-model tool scoring over legal evidence blocks. \\
\bottomrule
\end{tabularx}
\end{table}

\paragraph{Uncertainty baseline.}
For each block type $b$, Uncertainty averages the training-set variances of the available features in $b$. Every legal query $(i,b)$ receives that same fixed score, regardless of county $i$. At each step, the method selects a highest-scoring pair with deterministic tie-breaking, reveals its measurements and updates the mask. After $K$ queries, a separate ridge regression model predicts utilities from the observed evidence, and the shared exact solver selects a slate.

\paragraph{Language-model baselines.}
ReAct and Toolformer use Gemma-3-4B-IT with deterministic generation, at most 96 new tokens per response, and the shared query budget $K$. Query scores or rankings are parsed from JSON, score lines, or ranked mentions. Invalid outputs trigger a deterministic fallback based on public descriptors. Both methods use the mask in Appendix~\ref{app:evidence}. Our Toolformer implementation uses tool scoring without the original self-supervised training stage. MOVE uses a separate frozen evidence encoder.

\paragraph{Component comparisons.}
The variants in Table~\ref{tab:ablation} share a predictor architecture. The comparison is descriptive because sharing an architecture does not imply identical fitted weights.

\subsection{Metrics and statistical units}
\label{app:statistics}
For episode $t$, selected support $S_t$, and oracle support $S_t^\star$,
\[
 \mathrm{UR}_t=\frac{(u_t^\star)^\top\hat s_t}{(u_t^\star)^\top s_t^\star},\qquad
 \mathrm J_t=\frac{|S_t\cap S_t^\star|}{|S_t\cup S_t^\star|}.
\]
Utility ratio requires a positive oracle denominator. For base context $c$ and its three policy objectives $\mathcal P$, policy response is
\[
 \mathrm{PR}_c=\frac{2}{|\mathcal P|(|\mathcal P|-1)}
 \sum_{p<p'}\left(1-\frac{|S_{c,p}\cap S_{c,p'}|}{|S_{c,p}\cup S_{c,p'}|}\right).
\]
Utility and Jaccard are averaged over episodes; policy response is averaged over contexts. Equal-size groups of three objectives give the same overall mean under equal-weight context averaging. Slice averages use only eligible episodes.

Paired intervals use 500 base-context bootstrap resamples, preserving method pairing and all three objectives of each context. The binding comparison contains 31 episodes in 21 contexts. Table~\ref{tab:intervals} gives marginal 95\% intervals for individual contrasts under this subset-resampling scheme. The uncertainty analysis holds the trained systems fixed and treats base contexts as the resampling units.
\FloatBarrier
\endgroup

\clearpage
\section{Additional results}
\label{app:results}
\setlength{\intextsep}{8pt}
\renewcommand{\arraystretch}{1.04}
Tables~\ref{tab:main} and~\ref{tab:ablation} report aggregate and component results. The tables below provide the full objective and constraint breakdowns and the corresponding uncertainty intervals. Figures~\ref{fig:objectives} and~\ref{fig:toolmix} show the same utility means and query-source proportions.

\subsection{Component values}
Table~\ref{tab:ablation} reports the complete MOVE-family component results, including policy response. Its variance-only variant shares the MOVE family; Uncertainty is the separate system in Table~\ref{tab:main}.

\subsection{Policy objectives}
\begin{table}[H]
\centering
\caption{Complete objective-wise test results. Overall utility and Jaccard repeat Table~\ref{tab:main} to make the breakdown self-contained.}
\label{tab:objective}
\small
\begin{tabular}{lrrrrr}
\toprule
Method & Overall & Incidence & Severe & Equity & Jaccard \\
\midrule
Ridge plug-in & 0.791 & 0.709 & 0.807 & 0.858 & 0.352 \\
DFL plug-in & 0.772 & 0.720 & 0.778 & 0.818 & 0.346 \\
Uncertainty & 0.814 & 0.744 & 0.833 & 0.865 & 0.384 \\
EDDI & 0.797 & 0.717 & 0.816 & 0.860 & 0.374 \\
Dynamic MI & 0.809 & 0.728 & 0.829 & 0.871 & 0.379 \\
ACO & 0.797 & 0.724 & 0.810 & 0.856 & 0.344 \\
ReAct & 0.811 & 0.713 & 0.850 & 0.869 & 0.363 \\
Toolformer & 0.795 & 0.692 & 0.833 & 0.859 & 0.361 \\
\midrule
\method{} & \textbf{0.878} & \textbf{0.850} & \textbf{0.866} & \textbf{0.919} & \textbf{0.486} \\
\bottomrule
\end{tabular}
\end{table}
The strongest external baseline differs by objective: uncertainty acquisition for incidence, ReAct for severe outcomes, and dynamic MI for equity. The three fixed objectives each contribute 32 test episodes.

\subsection{Oracle-binding status}
\begin{table}[H]
\centering
\caption{Utility and overlap on oracle-binding and nonbinding episodes. Both groups use the same constrained final solver.}
\label{tab:binding}
\small
\begin{tabular}{lrrrr}
\toprule
 & \multicolumn{2}{c}{Utility ratio} & \multicolumn{2}{c}{Jaccard} \\
\cmidrule(lr){2-3}\cmidrule(lr){4-5}
Method & Binding & Nonbinding & Binding & Nonbinding \\
\midrule
Ridge plug-in & 0.798 & 0.788 & 0.382 & 0.337 \\
DFL plug-in & 0.771 & 0.772 & 0.359 & 0.339 \\
Uncertainty & 0.816 & 0.813 & 0.400 & 0.377 \\
EDDI & 0.802 & 0.795 & 0.391 & 0.366 \\
Dynamic MI & 0.799 & 0.814 & 0.400 & 0.369 \\
ACO & 0.794 & 0.798 & 0.355 & 0.339 \\
ReAct & 0.821 & 0.806 & 0.389 & 0.351 \\
Toolformer & 0.808 & 0.788 & 0.399 & 0.342 \\
\midrule
\method{} & \textbf{0.866} & \textbf{0.884} & \textbf{0.472} & \textbf{0.493} \\
\bottomrule
\end{tabular}
\end{table}
The evaluator assigns binding status when the constrained oracle selection differs from the unconstrained top-four selection. The two groups contain 31 and 65 episodes. MOVE attains higher utility and overlap in both groups, with larger gains in the nonbinding group. Acquisition uses the same information protocol in both groups.

\clearpage
\subsection{Compact objective and slice summary}
\begin{table}[H]
\centering
\caption{Utility across policy objectives and oracle-binding episodes. The best comparator is selected separately within each column; no single baseline achieves all four comparator values. Full method-wise results appear in Tables~\ref{tab:objective} and~\ref{tab:binding}.}
\label{tab:summaryslices}
\small
\begin{tabular}{lrrrr}
\toprule
 & Incidence & Severe outcomes & Equity & Binding \\
\midrule
Best same-budget baseline & 0.744 & 0.850 & 0.871 & 0.821 \\
\method{} & \textbf{0.850} & \textbf{0.866} & \textbf{0.919} & \textbf{0.866} \\
Absolute difference & +0.106 & +0.016 & +0.048 & +0.045 \\
\bottomrule
\end{tabular}
\end{table}
Each comparator value is the maximum over the corresponding column in Tables~\ref{tab:objective} and~\ref{tab:binding}. Figure~\ref{fig:objectives} shows all six same-budget external methods.

\subsection{Reported uncertainty intervals}
\begin{table}[H]
\centering
\caption{Marginal 95\% subset-bootstrap intervals for system means and paired contrasts, using 500 resamples of 32 base contexts. The binding contrast uses 31 episodes in 21 contexts.}
\label{tab:intervals}
\small
\begin{tabular}{lrr}
\toprule
Method or contrast & Mean/difference & 95\% interval \\
\midrule
Uncertainty utility & 0.814 & [0.788, 0.841] \\
ReAct utility & 0.811 & [0.784, 0.835] \\
Toolformer utility & 0.795 & [0.777, 0.818] \\
\method{} utility & 0.878 & [0.852, 0.902] \\
\midrule
\method{} minus uncertainty: utility & +0.064 & [0.033, 0.096] \\
\method{} minus uncertainty: Jaccard & +0.102 & [0.045, 0.164] \\
\method{} minus ReAct: binding utility & +0.045 & [0.011, 0.074] \\
\bottomrule
\end{tabular}
\end{table}
Each interval applies to its listed mean or paired contrast. Component ablations in Table~\ref{tab:ablation} are reported as point estimates.

\subsection{Source usage}
\label{app:diagnostics}
Figure~\ref{fig:toolmix} in the main text visualizes the source mix across the three policy cards.

The source proportions describe how queries are distributed under each objective. Removing semantic descriptors yields slightly higher policy response (0.808 versus 0.801) and lower utility (0.852 versus 0.878). These two metrics separate changes in the selected sets from their allocation utility; the proportions alone do not identify the utility contribution of each source.
\FloatBarrier

\end{document}